\PassOptionsToPackage{sort&compress}{natbib}
\documentclass{fairmeta}
\usepackage{amsmath,amsfonts,amssymb,amsthm,mathtools,bm}
\usepackage{microtype}
\usepackage{graphicx}
\usepackage{booktabs,multirow,makecell}
\usepackage{float}
\usepackage{multicol}
\usepackage{algorithm,algorithmicx,algpseudocode}
\usepackage{xcolor}

\usepackage{url}
\newtheorem{definition}{Definition}
\newtheorem{assumption}{Assumption}
\newtheorem{theorem}{Theorem}
\newtheorem{proposition}{Proposition}
\newtheorem{corollary}{Corollary}

\newcommand{\R}{\mathbb R}
\newcommand{\E}{\mathbb E}
\newcommand{\1}{\mathbf 1}
\newcommand{\Law}{\mathcal L}
\newcommand{\cR}{\mathsf R}
\newcommand{\cQ}{\mathsf Q}
\newcommand{\ebd}{\varepsilon_{\mathrm{bd}}}
\newcommand{\pv}{\operatorname{p.v.}}

\setcitestyle{numbers,square,comma}
\providecommand{\appendices}{\appendix}
\providecommand{\thesubsectiondis}{\thesubsection.}
\AtBeginEnvironment{table}{\setlength{\tabcolsep}{2pt}}
\AtBeginEnvironment{tabular}{\footnotesize}
\AtBeginEnvironment{thebibliography}{\FloatBarrier}

\title{Fractional Score Probability Flows for L\'{e}vy Bridge Generative Models}

\author[1,2]{Tianfu Qi}
\author[1]{Jun Wang}
\author[2]{Jun Zhang}
\affiliation[1]{University of Electronic Science and Technology of China}
\affiliation[2]{Hong Kong University of Science and Technology}
\metadata[Emails]{\texttt{202311220634@std.uestc.edu.cn; junwang@uestc.edu.cn; eejzhang@ust.hk}}

\begin{document}

\abstract{
Diffusion models and diffusion bridge models utilize Brownian motion as the forward dynamic process, which corresponds to the local score function as the additional drift for inverse sampling. In recent years, the non-Gaussian dynamics have demonstrated improved performance in generation and translation tasks. In this paper, we focus on the bridge model driven by the L\'{e}vy process and develop the corresponding reverse sampler. Specifically, we find that both the conventional score function and fractional score are insufficient to construct the L\'{e}vy bridge models. Instead, we introduce the ordered bridge fractional score. To address the difficulty of reverse jump sampling, we derive a deterministic ordinary differential equation (ODE) with the same time marginals and derive the velocity field that needs to be learned by the neural networks. It is shown that the denoising score matching (DSM) framework is still applicable for L\'{e}vy bridge models. As a complementary analysis, the theoretical behaviors and properties of the L\'{e}vy bridge models and sampling algorithm are analyzed. Experimental validations are conducted on several datasets, e.g., CIFAR-10, CelebA-64 and AFHQ-64. Our approach achieves the best performance on the considered tasks, including image denoising and inpainting, with different metrics.
}

\maketitle

\section{Introduction}
Diffusion bridge models have gained increasing attention in recent years and have outperformed conventional diffusion models in many tasks, including image inpainting~\cite{liu2023i2sb}, super-resolution~\cite{yue2024goub,zhu2025unidb}, deblurring~\cite{liu2023i2sb,wang2026rdbm}, and paired image-to-image translation~\cite{li2023bbdm,zhou2024ddbm}. Score-based diffusion models perturb data by a tractable stochastic process and learn either its reverse dynamics or a deterministic probability flow \cite{song2021score}. For a Brownian reference, the local score $\nabla\log p_t$ is sufficient for both constructions. Although this formulation provides a general route from simple noise to data, an unconditional noising process does not encode a prescribed observation as its terminal state. Conditional restoration must therefore supply that observation through an additional conditioning mechanism \cite{chung2023dps,kawar2022ddrm}. Bridge models instead incorporate endpoint information into the stochastic transport, allowing an observed image to serve as the starting point of reverse sampling~\cite{liu2023i2sb,zhou2024ddbm}.

Motivated by this, the bridge model is developed, which adds a constraint on the endpoint. In this case, every starting point is coupled with the endpoint, which is achieved through introducing an additional drift in the forward dynamics. For example, the denoising diffusion bridge model (DDBM) utilizes Doob's $h$-transform and constructs the diffusion bridge. This model does not require that the endpoint follow a standard random distribution and therefore, the number of reverse-sampling steps can be smaller than that of conventional diffusion methods. Meanwhile, the coupling properties make it very suitable for specific tasks such as style translations. When the coupling is not accessible, the coupling scheme should also be optimized to reach the optimal transport. In this way, the Schrödinger bridge models are necessary, which are more flexible and general than the DDBM~\cite{de2021dsb,leonard2014survey}.

Both diffusion generative models and diffusion bridge models apply the Wiener process to drive the dynamics. In recent years, Lévy-driven generative models have received increasing attention. Compared to generative models driven by a Wiener process, their reference dynamics include jumps, leading to nonlocal reverse dynamics. Their reverse dynamics are much more complicated and cannot be described solely by the local information. In this case, the reverse sampling algorithm is more challenging to design. In \cite{yoon2023levy}, the L\'{e}vy--It\^o model (LIM) is studied and the fractional score function is used to facilitate reverse sampling. Meanwhile, under some approximations, it is shown that the denoising score matching (DSM) framework~\cite{vincent2011connection} is still valid and the network should regress the isotropic $\alpha$-stable noise. It has been shown that the non-Gaussian dynamics admit special advantages in mode coverage and generation performance.

Motivated by the above observations, we ask the following questions:

\begin{quote}
\noindent\fbox{\begin{minipage}{\dimexpr\linewidth-4\fboxsep-0\fboxrule\relax}
\color{black}
\textit{1. What happens to the forward and backward dynamics when we combine bridge models and L\'{e}vy processes?\\
2. What should we learn and how should we design the reverse sampling algorithm? Moreover, is there a performance gain compared to existing models?}
\end{minipage}}
\end{quote}

To answer the above questions, we try to establish the Levy bridge models in this work. The main contributions of this paper can be summarized as follows:
\begin{enumerate}
\item \textbf{Model formulation.} We formulate a L\'{e}vy bridge generative framework for paired data and derive its deterministic probability-flow ordinary differential equation (ODE). The resulting ordered bridge fractional score preserves the temporal orientation between the two endpoint potentials, which cannot be recovered from the instantaneous bridge density alone.

\item \textbf{Learning and sampling.} We decompose the ordered bridge score into a standard stable DSM component and an endpoint correction, leading to a practical two-part regression framework. It is proved that DSM is still applicable for the correction term training. Based on these analyses, an ODE inverse sampler is developed.

\item \textbf{Theoretical analysis.} We provide a stability bound that propagates initialization, velocity approximation, and numerical errors to the generated distribution. We further show that the ordered segment current recovers the Brownian bridge probability flow under a small jump diffusion scaling with finite covariance.

\item \textbf{Experimental validations.} We validate its advantages through various experiments, including image denoising and inpainting. Numerical results showcase that our Levy bridge model achieves better performance under most of the tasks with different configurations. Moreover, reverse sampling with fewer steps is compared, which indicates that our method admits the lowest performance loss compared to baselines.
\end{enumerate}

Finally, we briefly describe the organization of this paper. Section~\ref{sec:preliminaries} introduces the reference dynamics, bridge conditioning and score conventions. Section~\ref{sec:bridge-model} derives the ordered bridge fractional score and its exact marginal probability flow. The regression objective, evaluations of training targets and the reverse sampling algorithms are developed in Section~\ref{sec:learning}. In Section~\ref{sec:theory} some theoretical results are provided. Section~\ref{sec:related-work} reviews related works, and Section~\ref{sec:experiments} presents the numerical experiments to validate the advantages of our method. Finally, Section~\ref{sec:conclusion} concludes this paper.

\section{Preliminaries and Problem Formulation}
\label{sec:preliminaries}

\subsection[Diffusion bridge models and Doob's h-transform]{Diffusion bridge models and Doob's $h$-transform}
Let $X_t\in\R^d$, $0\leq t\leq T$, denote the reference state, with dimension $d\geq1$ and horizon $T>0$. Let $W_t$ be standard $d$-dimensional Brownian motion, $b_t:\R^d\to\R^d$ the drift, and $\sigma_t\in\R^{d\times d}$ the diffusion coefficient. Write $\cR$ for the reference path law. Let the continuous reference process be the additive diffusion as follows:
\begin{equation}
  d X_t=b_t(X_t) d t+\sigma_t d W_t,
 \qquad a_t=\sigma_t\sigma_t^\top,
 \label{eq:reference-diffusion}
\end{equation}

Let $r_{s,t}(x,z)$ denote its transition density from state $x$ at time $s$ to state $z$ at time $t$. For a fixed initial endpoint $x_0$, define the past potential $f_t^{x_0}(x):=r_{0,t}(x_0,x)$. For a hard terminal endpoint $X_T=y$, the future potential is $h_t^y(x):=r_{t,T}(x,y)$. Unlike the conventional diffusion models, whose endpoints are usually Gaussian noise, the diffusion bridge models condition the terminal state on a prescribed observation through introducing additional drift into the forward dynamics. One of the most useful and simplest ways is based on Doob's $h$-transform \cite{fitzsimmons1993bridges}. The forward stochastic differential equation (SDE) of the diffusion bridge model is given as follows:
\begin{equation}
  d X_t=\left[b_t(X_t)+a_t\nabla\log h_t^y(X_t)\right] d t+\sigma_t d W_t.
 \label{eq:brownian-doob-sde}
\end{equation}

For state-independent $a_t$, its deterministic probability-flow velocity is
\begin{equation}
 v_t^{\rm diff}=b_t+a_t\nabla\log h_t^y-\frac12a_t\nabla\log q_t^{x_0,y}
 =b_t+\frac12a_t\left(\nabla\log h_t^y-\nabla\log f_t^{x_0}\right),
 \label{eq:diffusion-bridge-pf}
\end{equation}
where for fixed endpoints $(x_0,y)$, the Markov property and Bayes' rule give the hard bridge marginal $q_t^{x_0,y}(x)=\frac{r_{0,t}(x_0,x)r_{t,T}(x,y)}{r_{0,T}(x_0,y)}=\frac{f_t^{x_0}(x)h_t^y(x)}{h_0^y(x_0)}$. DDBM uses this continuous Gaussian bridge structure with paired endpoints and learns the conditional quantities required to transport the data-mixture bridge backward from the observed endpoint to the target distribution \cite{zhou2024ddbm}. The purpose of this paper is to determine the nonlocal replacement of \eqref{eq:diffusion-bridge-pf} when Brownian perturbations are replaced by stable jumps. Let $\pi_{\rm data}(dx_0,dy)$ be the prescribed joint law of paired endpoints $(X_0,Y)$, and let $\pi_{\rm data}(dx_0| y)$ be its conditional initial law. Thus, the data bridge mixture conditioned on $Y=y$ is $\bar q_t^y(x)=\int q_t^{x_0,y}(x)\pi_{\rm data}( d x_0| y)$.

The previous bridge formula conditions on one exact endpoint. It is useful to include soft terminal preferences and terminal sets in the same construction. A nonnegative function $g_y(u)$ assigns a weight to a terminal state $u$: large $g_y(u)$ means that paths ending at $u$ receive more probability. In \cite{qi2026sddbm}, the authors demonstrated the flexibility of the soft ending constraint on denoising diffusion bridge models. Let $g_y:\R^d\to(0,\infty)$ be measurable with finite, nonzero reference expectation and define
\begin{equation}
 h_t^y(x)=\E_{\cR}[g_y(X_T)| X_t=x]
 =\int r_{t,T}(x,u)g_y(u) d u.
 \label{eq:h-potential}
\end{equation}
Here we can set $g_y(u)=\exp[-\ell_{\rm term}(u,y)/\kappa_g]$ instead of the degenerate distribution. The terminal cost is $\ell_{\rm term}:\R^d\times\R^d\to[0,\infty)$, and $\kappa_g>0$ controls its softness. In this way, we provide the conditioned transition kernel of $X_t$ with the soft constraints in the following proposition. Its proof can be found in Appendix \ref{app:soft-transition-proof}.

\begin{proposition}[Conditioned transition kernel of $X_t$ with soft endpoint constraint]
\label{prop:Conditioned marginal of X_t}
Based on the definitions of $r_{s,t}(x,z)$ and $h_t^y(x)$, we have $q_{s,t}^y(x,z)=r_{s,t}(x,z)h_t^y(z)/h_s^y(x)$ where $q_{s,t}^y(x,z)$ represents the transition kernel from $X_s=x$ to $X_t=z$ with the endpoint center $y$.
\end{proposition}

\textbf{Remark 1}: Although the subsequent analysis and design can also be extended to a soft ending constraint, we still mainly focus on the hard ending restriction for analysis and experimental results to avoid unnecessary confusion.

\subsection[Alpha-stable L\'{e}vy dynamics]{$\alpha$-stable L\'{e}vy dynamics}
Our main reference is an additive isotropic symmetric $\alpha$-stable jump diffusion. Its forward SDE is given as follows:
\begin{equation}
  d X_t=b_t(X_{t-}) d t+\sigma_t d W_t+\gamma_t d L_t^\alpha,
 \qquad \E e^{i\xi^\top(L_t^\alpha-L_s^\alpha)}
 =e^{-(t-s)\|\xi\|^\alpha},
 \label{eq:additive-stable-sde}
\end{equation}
where $\alpha\in(0,2)$. $W$ and $L^\alpha$ are mutually independent. $a_t:=\sigma_t\sigma_t^\top$ is state independent and $\gamma_t\geq0$. To state the Doob transform once in a form that also covers non-stable jump references, write the reference jump kernel as $\nu_t(x, d z)$. For \eqref{eq:additive-stable-sde}, we have $\nu_t(x, d z)=\gamma_t^\alpha\nu_\alpha( d z)$ where $\nu_\alpha$ represents the standard Levy measure. Its corresponding forward generator is \cite{applebaum2009levy}
\begin{align}
 \mathcal L_t\phi(x)=b_t(x)\cdot\nabla\phi(x)
 +\frac12\operatorname{tr}\!\left(a_t \nabla^2\phi(x)\right)+\int_{\R^d\setminus\{0\}}
 \big[\phi(x+z)-\phi(x)-\chi(z)\cdot\nabla\phi(x)\big]\nu_t(x, d z),
 \label{eq:reference-generator}
\end{align}
where $\phi\in C_c^2(\R^d)$ is a compactly supported twice continuously differentiable test function, $\chi(z):=z\1_{\{\|z\|\leq1\}}$ and $\int(1\wedge\|z\|^2)\nu_t(x, d z)<\infty$. The pure stable specialization sets $a_t=0$ and uses $\nu_\alpha( d z)=c_{d,\alpha}\|z\|^{-d-\alpha} d z$, with $c_{d,\alpha}>0$ fixed by the characteristic-function normalization in \eqref{eq:additive-stable-sde}. This measure has polynomial tails and infinite mass near the origin. Thus, the compensated integral is especially essential for $\alpha\geq1$.

It is well known that the stable jump generator corresponds to the fractional operator, i.e., $-(-\Delta)^{\alpha/2}$ \cite{applebaum2009levy}. For state-independent $a_t$ and the additive stable kernel, the adjoint equation for the reference density $p_t$ is given as
\begin{align}
 \partial_t p_t(x)=-\nabla\cdot(b_t(x)p_t(x))
 +\frac12\sum_{i,j}\partial_{ij}\!\left((a_t)_{ij}p_t(x)\right)
 -\gamma_t^\alpha(-\Delta)^{\alpha/2}p_t(x).
 \label{eq:stable-fpe}
\end{align}

In general, the stochastic inverse sampling of stable L\'{e}vy models needs the global density ratio, which is intractable. Nevertheless, it can be solved via converting the forward SDE into an ODE which admits the same marginal distributions as those of the SDE. Define the ordinary and fractional scores by
\begin{equation}
 s_2[p](x)=\nabla\log p(x),\qquad
 s_\alpha[p](x)=\frac{(-\Delta)^{(\alpha-2)/2}\nabla p(x)}{p(x)}.
 \label{eq:two-scores}
\end{equation}

The Fourier multiplier identity $(-\Delta)^{\alpha/2}p=-\nabla\cdot\left((-\Delta)^{(\alpha-2)/2}\nabla p\right)$ holds because the right side has multiplier $-(i\xi)^\top(i\xi)\|\xi\|^{\alpha-2}=\|\xi\|^\alpha$. For state-independent $a_t$, substitution into \eqref{eq:stable-fpe} gives
\begin{equation}
 \partial_t p_t=-\nabla\cdot(p_tv_t^{ref}),\qquad
 v_t^{ref}=b_t-\tfrac12a_ts_2[p_t]-\gamma_t^\alpha s_\alpha[p_t].
 \label{eq:unconditioned-probability-velocity}
\end{equation}

\eqref{eq:unconditioned-probability-velocity} is the unconditional LIM probability flow. \cite{yoon2023levy} has proven that the fractional operator is equivalent to the stable noise regression with the aid of the DSM framework. Equivalently, we can obtain this conclusion directly by the following proposition, which can also be considered as a simpler alternative proof. The detailed proof can be relegated to Appendix \ref{app:stable-denoising-proof}.

\begin{proposition}[Stable denoising identity]
\label{prop:stable-denoising}
Let $G_{\alpha,\tau}$ denote the centered isotropic stable density with scale $\tau>0$ and characteristic function
$\hat G_{\alpha,\tau}(\xi)=e^{-\tau^\alpha\|\xi\|^\alpha}$, and let
$X=mX_0+\tau L_1^\alpha$ have density $p$, where $m\in\R$ and $L_1^\alpha$ is independent of $X_0$. Then
\begin{align}
 s_\alpha[p](x)
 &=-\frac{1}{\alpha\tau^\alpha}
 \E[x-mX_0| X=x].
 \label{eq:stable-denoising-identity}
\end{align}
\end{proposition}

Thus, fractional score matching can be implemented by stable noise regression even though $G_{\alpha,\tau}$ has no elementary closed form for generic $\alpha$. The above procedure also motivates us to investigate whether it is still valid for L\'{e}vy bridge models. In fact, \eqref{eq:stable-denoising-identity} explains both the strength and the limitation of existing fractional denoising: it supplies the one-sided score of a stable convolution. Nevertheless, a bridge density is the product of past and future potentials. The rest of the paper determines exactly which term replaces $s_\alpha[p_t]$ after conditioning.

\subsection{Assumptions}

Here, we introduce some regularity assumptions used in the remaining paper. Unless otherwise specified, we assume that the following conditions are valid.

\begin{assumption}[Regular bridge regime]
\label{ass:regular}
For every compact set $\mathsf K\subset\R^d$ and $0<\ebd<T/2$: (i) $r_{s,t}(x,y)>0$ and is $C^{1,2}$ in $(s,x)$ for $s<t$ where $C^{1,2}$ denotes one continuous time derivative and continuous spatial derivatives through order two; (ii) $b,a$ and the derivatives used below are locally bounded; (iii) the active endpoint potentials are positive and have the stated spatial regularity; (iv) every symmetrized jump integral and interchange of differentiation and integration used below is justified; and (v) the Fokker--Planck and continuity equations have unique positive solutions on $[\ebd,T-\ebd]$. Infinite activity identities are interpreted as principal values or limits of symmetrically truncated kernels.
\end{assumption}

\begin{figure}[ht]
\centering
\includegraphics[width=6.6in]{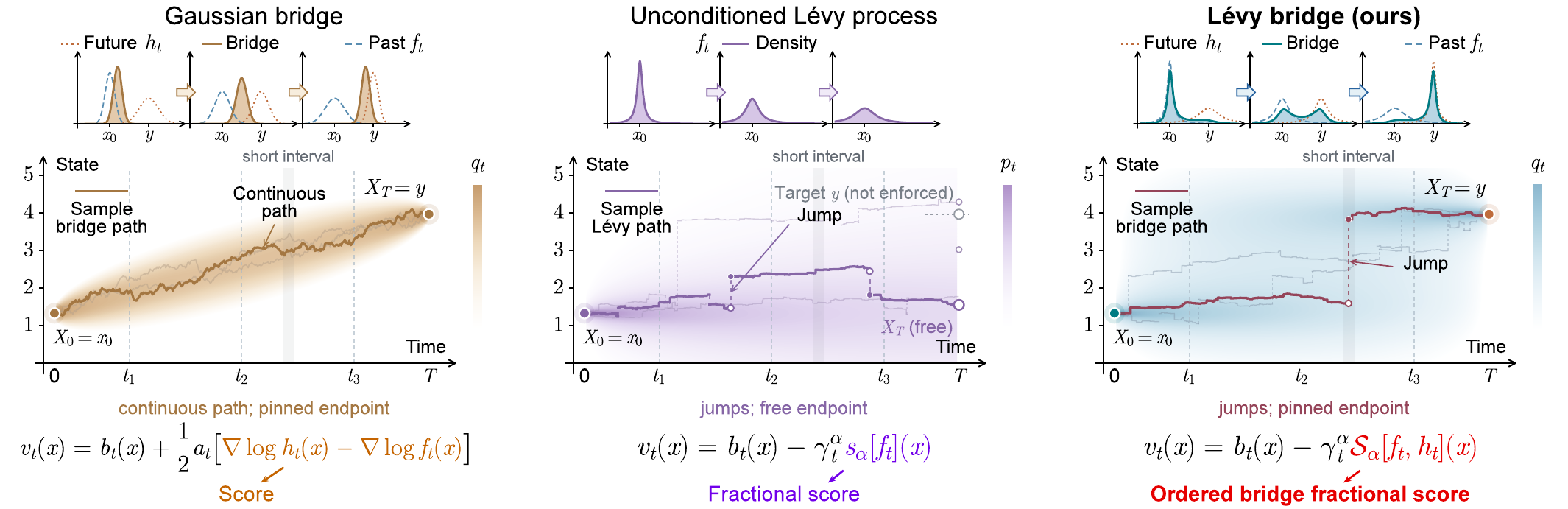}
\caption{Mechanism illustration of the L\'{e}vy bridge generative models with hard endpoint restriction. The L\'{e}vy bridge model combines the main properties of bridge models and the unconditional L\'{e}vy process: (1) there are jumps within the path sample, which allow sudden changes in the state since its transition density is heavy-tailed; (2) endpoint constraints result in a higher density of paths whose states are closer to $y$ as the end time approaches. The reverse velocity fields of Gaussian bridge and unconditional L\'{e}vy process are based on score function and fractional score function, whereas our method is built up on the proposed \textbf{ordered bridge fractional score (Definition \ref{def:ordered-score})}.}
\label{fig:levy_bridge_mechanism}
\end{figure}

\section{L\'{e}vy Bridge Generative Models}
\label{sec:bridge-model}
\subsection{Doob-Transformed L\'{e}vy Bridges}
\label{sec:doob-bridges}

Proposition~\ref{prop:Conditioned marginal of X_t} identifies the transformed transition kernel. We next compute its infinitesimal generator, which determines the conditioned drift, Brownian covariance and jump measure.
\begin{proposition}[Generator of the conditioned process]
\label{prop:doob-generator}
Under Assumption~\ref{ass:regular} and the transition kernel $q_{s,t}^y(x,z)$, the generator is given as follows:
\begin{equation}
 \mathcal L_t^{h,y}\phi
 =\frac{1}{h_t^y}\big[\mathcal L_t(h_t^y\phi)-\phi\mathcal L_t h_t^y\big].
 \label{eq:compact-h-generator}
\end{equation}

With the truncation notation in \eqref{eq:reference-generator}, it has characteristics
\begin{equation}
    a_t^{h,y}(x)=a_t ,\label{eq:h-a}
\end{equation}
\begin{equation}
    b_t^{h,y}(x)=b_t(x)+a_t \nabla\log h_t^y(x)+\int\chi(z)\left[\frac{h_t^y(x+z)}{h_t^y(x)}-1\right]\nu_t(x, d z). \label{eq:h-drift}
\end{equation}
\begin{equation}
    \nu_t^{h,y}(x, d z)=\frac{h_t^y(x+z)}{h_t^y(x)}\nu_t(x, d z),\label{eq:h-nu}
\end{equation}
\end{proposition}

The proof in Appendix~\ref{app:doob-proof} expands every product term. \eqref{eq:h-a} says conditioning does not change the Brownian covariance, which is consistent with the intuition. \eqref{eq:h-drift} contains the familiar local Doob drift $a\nabla\log h$ plus a compensation term for small jumps. Most importantly, \eqref{eq:h-nu} implies that every reference jump $x\to x+z$ has its rate multiplied by $\frac{h_t^y(x+z)}{h_t^y(x)}$. If the candidate destination $x+z$ has greater probability of satisfying the terminal preference than the present point $x$, this ratio exceeds one and the jump is encouraged. If it has smaller remaining terminal likelihood, the jump is suppressed. Thus even when the reference measure $\nu( d z)$ is translation invariant and symmetric, the bridge jump measure generally depends on $t$, $x$, and the direction $z$.

In the following, motivated by the formulation in \eqref{eq:unconditioned-probability-velocity}, we next derive the deterministic marginal current and its learnable target.

\subsection{The ordered bridge fractional score}
\label{sec:flow}

For a finite-activity kernel, or after symmetric truncation of an infinite-activity kernel, the jump forward equation is the standard gain--loss balance as follows:
\begin{equation}
 \partial_tq_t(x)\big|_{\rm jump}
 =\int\big[q_t(x-z)k_t(x-z,z)-q_t(x)k_t(x,z)\big] d z,
 \label{eq:master-equation}
\end{equation}
where $q_t$ is the current state density and $k_t(x,z)$ is the jump rate density for a displacement $z$ from state $x$. \eqref{eq:master-equation} is equivalent to the master equation: $q_t(x-z)k_t(x-z,z)$ is the incoming rate of density arriving at $x$ from $x-z$, while $q_t(x)k_t(x,z)$ is the outgoing rate from $x$. The following current representation is obtained by applying the fundamental theorem of calculus along each jump segment,
\begin{equation}
 J_{q,k}(t,x)
 =\int_{\R^d}\int_0^1zq_t(x-\vartheta z)
 k_t(x-\vartheta z,z) d\vartheta d z,
 \label{eq:segment-current}
\end{equation}
\begin{equation}
 -\nabla\cdot J_{q,k}
 =\partial_tq_t\big|_{\rm jump}.
 \label{eq:flux-identity}
\end{equation}

Write $k_t^{h,y}(x,z)\,dz:=\nu_t^{h,y}(x,dz)$ for the conditioned jump rate density. Appendix~\ref{app:known-current} provides detailed derivations of \eqref{eq:segment-current} and \eqref{eq:flux-identity}. Because \eqref{eq:segment-current} represents the full uncompensated gain--loss operator, it must be paired with the transport drift $\bar b_t^{h,y}(x):=b_t^{h,y}(x)-\pv\int\chi(z)k_t^{h,y}(x,z) d z$ rather than with the compensated characteristic $b_t^{h,y}$ itself; otherwise the first moment of the small jumps is counted twice. The local probability velocity equals $v_{\rm loc}(t,x)=\bar b_t^{h,y}(x)-[2q_t(x)]^{-1}\nabla\cdot(a_t q_t(x))$, where the $i$th component of $\nabla\cdot(aq)$ is $\sum_j\partial_j(a_{ij}q)$.

We now apply the current representation to the symmetric stable reference in \eqref{eq:additive-stable-sde}.  Fix the endpoints and abbreviate $q_t:=q_t^{x_0,y}=f_th_t/\mathcal Z$, where $f_t:=f_t^{x_0}$, $h_t:=h_t^y$ and $\mathcal Z:=h_0^y(x_0)$, and
$k_t(z) d z=\gamma_t^\alpha\nu_\alpha( d z)$.  Substituting the forward Doob rate $k_t^{h,y}(x,z):=k_t(z)h_t^y(x+z)/h_t^y(x)$ into \eqref{eq:segment-current} gives
\begin{align}
 J_t^{\rm jump}(x)
 &=\frac{\gamma_t^\alpha}{\mathcal Z}\pv\int\!\int_0^1
 z f_t(x-\vartheta z)h_t(x+(1-\vartheta)z)
  d\vartheta\nu_\alpha( d z),
 \label{eq:fh-current}
\end{align}
where the mass at the start of the segment is $q_t(x-\vartheta z)=f_t(x-\vartheta z)h_t(x-\vartheta z)/\mathcal Z$, while the Doob multiplier at that start is $h_t(x+(1-\vartheta)z)/h_t(x-\vartheta z)$. Note that the middle $h$ potentials cancel. Dividing \eqref{eq:fh-current} by $q_t(x)=f_t(x)h_t(x)/\mathcal Z$ cancels $\mathcal Z$ as well. Then, we are ready to define the ordered bridge fractional score in the following.

\begin{definition}[Ordered bridge fractional score]
\label{def:ordered-score}
For positive functions $f$ and $h$ for which the following symmetrized principal-value integral exists, the ordered bridge fractional score is defined as
\begin{align}
 \mathcal S_\alpha[f,h](x)
 &:=-\pv\int_{\R^d}\!\int_0^1 z
 \frac{f(x-\vartheta z)}{f(x)}
 \frac{h(x+(1-\vartheta)z)}{h(x)}
  d\vartheta\nu_\alpha( d z).
 \label{eq:ordered-bridge-score}
\end{align}
\end{definition}

According to Definition \ref{def:ordered-score}, we have $J_t^{\rm jump}/q_t=-\gamma_t^\alpha\mathcal S_\alpha[f_t,h_t]$.  For the mixed Brownian--stable SDE with state-independent $a_t$, the complete fixed-endpoint probability flow velocity equals
\begin{align}
 u_t(x;x_0,y)
 &=b_t(x)+\frac12a_t\big(\nabla\log h_t^y(x)-\nabla\log f_t^{x_0}(x)\big)
 -\gamma_t^\alpha\mathcal S_\alpha[f_t^{x_0},h_t^y](x).
 \label{eq:ordered-bridge-velocity}
\end{align}

Appendix~\ref{app:velocity-derivation} derives the local, compensation and jump terms in \eqref{eq:ordered-bridge-velocity} in detail. \eqref{eq:ordered-bridge-velocity} is the central trainable object of the paper. We remark that the ordered fractional bridge score is only valid when $t\in(0,T)$. At the two endpoints, the transition kernels are singular. However, we do not need to evaluate $\mathcal S_\alpha[f,h](x)$ at $t=0$ to recover $x_0$. As for the endpoint, we will exclude $t=T$ for inverse sampling and the initial time instant is set to $t=T-\ebd$.

\begin{theorem}[Bilinear fractional identity for an oriented bridge]
\label{thm:bilinear-identity}
Denote $F_\alpha:=(-\Delta)^{\alpha/2}$. Let $f,h$ be positive $C^2$ functions in the pointwise domain of $F_\alpha$. Then,
\begin{equation}
 \nabla\cdot\big(fh\mathcal S_\alpha[f,h]\big)
 =fF_\alpha h-hF_\alpha f.
 \label{eq:bilinear-fractional-identity}
\end{equation}

\end{theorem}

See Appendix \ref{app:bilinear-proof} for proofs. Theorem~\ref{thm:bilinear-identity} is the nonlocal replacement for the local Brownian product rule. The two terms $fF_\alpha h$ and $hF_\alpha f$ are exactly the jump contributions obtained by evolving the future potential backward and the past potential forward. Note that Theorem~\ref{thm:bilinear-identity} is a spatial identity for arbitrary admissible positive functions $f,h$. For a bridge, these functions are the forward and backward transition potentials, which additionally satisfy the two Kolmogorov equations. Substituting those equations converts the spatial identity into a statement about the time evolution of the bridge density, which is summarized in the following corollary.

\begin{corollary}[Stable bridge probability flow]
\label{thm:stable-bridge-flow}
Under Assumption~\ref{ass:regular}, let $q_t:=q_t^{x_0,y}=f_th_t/\mathcal Z$ be a fixed-endpoint bridge density of \eqref{eq:additive-stable-sde}.  Then $q_t$ satisfies $\partial_tq_t+\nabla\cdot(q_tu_t)=0$ with $u_t$ given by \eqref{eq:ordered-bridge-velocity}. Consequently, the ODE $\dot Z_t=u_t(Z_t;x_0,y)$ admits the marginal density $q_t$ whenever $Z_s\sim q_s$ and the continuity equation is well-posed. Conversely, at every time for which $\gamma_t>0$, its jump contribution determines $\mathcal S_\alpha[f_t,h_t]$ through
\begin{equation}
 \mathcal S_\alpha[f_t,h_t](x)
 =-\gamma_t^{-\alpha}\frac{J_t^{\rm jump}(x)}{q_t(x)}.
 \label{eq:score-current-equivalence}
\end{equation}
\end{corollary}

See Appendix \ref{app:bridge-flow-proof} for proofs. Corollary~\ref{thm:stable-bridge-flow} establishes existence of an exact deterministic marginal representation for each fixed endpoint pair. The next result addresses a different question that is crucial for learning: whether the velocity can be recovered from the instantaneous product density alone.

\begin{proposition}[Orientation antisymmetry]
\label{prop:orientation}
For every positive $f,h$ satisfying the principal-value assumptions, we have
\begin{equation}
 \mathcal S_\alpha[h,f](x)=-\mathcal S_\alpha[f,h](x).
 \label{eq:orientation-antisymmetry}
\end{equation}
\end{proposition}

\begin{corollary}[A bridge current is not identifiable from its density]
\label{cor:density-insufficient}
Unless $\mathcal S_\alpha[f,h]=0$, there is no single-valued functional $F(q)$ of the instantaneous density $q\propto fh$ such that
$F(q)=\mathcal S_\alpha[f,h]$ for every temporal orientation.
\end{corollary}

Proposition~\ref{prop:orientation} and Corollary~\ref{cor:density-insufficient} show that the ordered pairs $(f,h)$ and $(h,f)$ have the same normalized product density but opposite jump currents. For a time-homogeneous symmetric reference, this corresponds to viewing the same bridge in opposite temporal directions. Therefore the ordinary fractional score of $q\propto fh$ cannot identify the required direction of transport, and the ordered pair of endpoint potentials supplies information that the one-time density discards. This phenomenon also verifies that the conventional fractional score is not sufficient for constructing the L\'{e}vy bridge models, emphasizing the importance of the ordered bridge fractional score.

Next, we provide a straightforward corollary related to the basic properties of the ordered fractional score used later in the learning objective.

\begin{corollary}[Scale invariance and one-sided reductions]
\label{prop:ordered-reductions}
For constants $c_1,c_2>0$, we have $(1)$ $\mathcal S_\alpha[c_1f,c_2h]=\mathcal S_\alpha[f,h]$; $(2a)$ $\mathcal S_\alpha[f,1]=s_\alpha[f]$; $(2b)$ $\mathcal S_\alpha[1,h]=-s_\alpha[h]$.
\end{corollary}

In Corollary \ref{prop:ordered-reductions}, $(1)$ implies the scale invariance, which explains why endpoint normalizers never need to be estimated inside the velocity. $(2a)$ recovers the unconditional LIM flow when future conditioning is removed. $(2b)$ is its time-oriented counterpart.

\section{Learning the Bridge Flow}
\label{sec:learning}

\subsection{The exact split: stable DSM and an endpoint correction}
The previous analysis is conducted for the general forward dynamics \eqref{eq:additive-stable-sde}. From now on, to construct the trainable objective, we specialize \eqref{eq:additive-stable-sde} to the linear stable Ornstein--Uhlenbeck (OU) reference
\begin{equation}
  d X_t=-\beta(t)X_{t-} d t+\gamma(t) d L_t^\alpha.
 \label{eq:stable-ou}
\end{equation}

Here $\beta(t)$ is the scalar physical mean-reversion coefficient and $\gamma(t)\geq0$ is the stable noise scale, also written $\gamma_t$. Note that we herein omit the diffusion part in the sequel for two reasons. First, the score function stems from the local and linear operator and therefore, it is trivial to reintroduce it back into the forward dynamics at the velocity decomposition level. Second, without the diffusion part, we can compare the performance of specific tasks based on various dynamics more explicitly. Its conditional law has the location--scale form $X_t|X_s=x\overset d=m_{s,t}x+S_\alpha(\tau_{s,t})$, $m_{s,t}=\exp[-\int_s^t\beta(r) d r]$ and $\tau_{s,t}^\alpha=\int_s^t|m_{r,t}\gamma(r)|^\alpha d r$. Here, $S_\alpha(\tau)$ denotes a centered isotropic stable vector with characteristic function $\exp(-\tau^\alpha\|\xi\|^\alpha)$. We write $m_t:=m_{0,t}$ and $\tau_t:=\tau_{0,t}$ when the initial time is zero.

For the linear stable reference \eqref{eq:stable-ou}, write
$f_t^{x_0}(x)=G_{\alpha,\tau_t}(x-m_tx_0)$ and define the ordinary stable denoising target
\begin{equation}
 D_t(x,x_0):=-\frac{x-m_tx_0}{\alpha\tau_t^\alpha}
 =s_\alpha[f_t^{x_0}](x).
 \label{eq:fixed-dsm-target}
\end{equation}
This follows from Proposition~\ref{prop:stable-denoising}. Unlike the score of a data mixture, it is pointwise for a fixed $x_0$.  For any positive $f,h$, define the endpoint correction functional
\begin{equation}
 \mathcal C_\alpha[f,h]:=\mathcal S_\alpha[f,h]-s_\alpha[f].
 \label{eq:generic-endpoint-correction}
\end{equation}

For a fixed endpoint pair, the corresponding endpoint correction is
\begin{align}
 C_t(x;x_0,y):=\mathcal C_\alpha[f_t^{x_0},h_t^y](x)=-\pv\int\!\int_0^1 z
 \frac{f_t^{x_0}(x-\vartheta z)}{f_t^{x_0}(x)}
 \left[\frac{h_t^y(x+(1-\vartheta)z)}{h_t^y(x)}-1\right]
  d\vartheta\nu_\alpha( d z).
 \label{eq:bridge-correction}
\end{align}

Hence, the velocity of the pure stable fixed-endpoint probability flow exactly equals
\begin{equation}
 u_t(x;x_0,y)=b_t(x)-\gamma_t^\alpha
 \big[D_t(x,x_0)+C_t(x;x_0,y)\big].
 \label{eq:dsm-correction-velocity}
\end{equation}

This identity is the practical reason to retain fractional DSM. The term $D_t$ has the same closed-form stable noise regression target as LIM \cite{yoon2023levy}. Numerical evaluation is used only for $C_t$, which vanishes when the endpoint constraint is removed. Here, similar to DSM, $x_0$ is not accessible during the inference stage and we introduce $x_0$ into $C_t(x;x_0,y)$ to perform the conditional regression. To ensure that this operation leads to a predictor of the data-mixture bridge field, we describe a special family of functions that is important for efficient learning. We aim to establish the condition under which optimizing the neural network based on $l(x|x_0)$ is equivalent to optimizing it based on $l(x)$. This is the core of the following theorem.

\begin{theorem}[Conditionally trainable functions]\label{theorem_1}
\textit{Let $p(x,x_0)$ denote the joint state--endpoint density, with marginal $p(x)$ and posterior $p(x_0| x)$. Define the accurate target and conditional target as $l:\R^d\to\R^{d_{\rm out}}$ and $l(\cdot| x_0):\R^d\to\R^{d_{\rm out}}$, respectively. Here $d_{\rm out}\geq1$ is the output dimension. Assume that $l(x)$ and $l(x|x_0)$ are square-integrable. Denote the neural network by $f^{\theta}:\R^d\to\R^{d_{\rm out}}$, which is used to regress $l(x)$. Restrict the optimization to predictors satisfying $\E_{x\sim p(x)}\|f^\theta(x)\|^2<\infty$. Then, the optimization problem $\arg\min_{\theta}\mathbb{E}_{x\sim p(x)}[\Vert f^{\theta}(x)-l(x)\Vert^2]$ is equivalent to $\arg\min_{\theta}\mathbb{E}_{x,x_0\sim p(x,x_0)}[\Vert f^{\theta}(x)-l(x|x_0)\Vert^2]$ if
\begin{equation}\label{conditionally_trainable_conditions}
l(x)=\int l(x|x_0)p(x_0|x)dx_0
\end{equation}
and the functions $l(x)$ satisfying \eqref{conditionally_trainable_conditions} are referred to as conditionally trainable functions.}
\end{theorem}

See Appendix \ref{app:conditional-regression-proof} for proofs. Theorem \ref{theorem_1} provides sufficient conditions under which a wide range of functions can be used for network training. In fact, Theorem \ref{theorem_1} is general since it includes conventional training frameworks such as score matching and flow matching. It can be verified that
\begin{align}\label{score_is_MTF}
\nabla\log p(x_t)=&\frac{1}{p(x_t)}\nabla\int p(x_t|x_0)p(x_0)dx_0=\int \frac{\nabla p(x_t|x_0)}{p(x_t)p(x_t|x_0)}p(x_0)p(x_t|x_0)dx_0=\int \nabla\log p(x_t|x_0)p(x_0|x_t)dx_0
\end{align}

Hence, $\nabla\log p(x_t)$ belongs to the class of conditionally trainable functions. Similar derivations apply to the training of the conditional vector field in flow matching \cite{lipman2023flow}. More importantly, it can be verified that the integrand in \eqref{eq:bridge-correction} belongs to the class of conditionally trainable functions. Hence, it is reasonable to leverage the tractable $C_t(x;x_0,y)$ as the regression target.

\textbf{Remark 2}: Although the L\'{e}vy measure at $z=0$ is singular, under the principal-value regularity assumptions, $C_t$ is well defined. For practical Monte Carlo evaluation, we replace it by the symmetrically truncated correction $C_{t,\delta}$, which removes the singular small jump region and restricts the integral region $\Vert z\Vert\geq\delta$.

Let $\mathbb P_{\rm tr}$ denote the bridge training law obtained by sampling
$(X_0,Y)\sim\pi_{\rm data}$, $t\sim\lambda_{\rm time}$, where $\lambda_{\rm time}$ is the chosen probability law on interior training times, and
$X_t\sim q_t^{X_0,Y}$. Then, we train two networks, both conditioned on $(t,X_t,Y)$, with the following loss objectives:
\begin{align}
 \mathcal L_{\rm DSM}(\theta)
 &=\E_{\mathbb P_{\rm tr}}\|s_\theta(t,X_t,Y)-D_t(X_t,X_0)\|^2,
 \label{eq:bridge-dsm-loss}\\
 \mathcal L_{\rm corr}(\phi)
 &=\E_{\mathbb P_{\rm tr}}\|c_\phi(t,X_t,Y)-C_{t,\delta}(X_t;X_0,Y)\|^2.
 \label{eq:correction-loss}
\end{align}
where $s_\theta$ and $c_\phi$ are the $D_t$- and $C_{t,\delta}$-predictors, with parameters $\theta$ and $\phi$. Their learned pure-stable velocity is $\hat u_t(x,y):=b_t(x)-\gamma_t^\alpha[s_\theta(t,x,y)+c_\phi(t,x,y)]$.

\begin{proposition}[Bridge-target moments and interior-time averaging]
\label{prop:bridge-target-moments}
Fix $0<\alpha<2$ and a fixed hard endpoint pair $(x_0,y)$. Suppose that the linear stable reference is non-degenerate and its isotropic transition densities have the standard tail $G_{\alpha,\tau}(v)\asymp\|v\|^{-d-\alpha}$ as $\|v\|\to\infty$. Then, at each $0<t<T$ and for every $p>0$,
\begin{equation}
 \E_{X_t\sim q_t^{x_0,y}}\|D_t(X_t,x_0)\|^p<\infty
 \quad\Longleftrightarrow\quad p<d+2\alpha.
 \label{eq:bridge-target-moment-condition}
\end{equation}
Let $I=[\varepsilon_0,T-\ebd]$ where $\varepsilon_0,\ebd>0$ and $\varepsilon_0+\ebd<T$. Let $\lambda_I$ be any probability measure on $I$. Assume that $m_{0,t},m_{t,T},\tau_{0,t}$ and $\tau_{t,T}$ are continuous and strictly positive on $I$. Then,
\begin{equation}
 \E_{t\sim\lambda_I}\E_{q_t^{x_0,y}}\|D_t(X_t,x_0)\|^p<\infty
 \quad\Longleftrightarrow\quad p<d+2\alpha.
 \label{eq:bridge-target-time-average}
\end{equation}
\end{proposition}

Appendix~\ref{app:moments-proof} proves both the fixed-time threshold and the uniform estimate required for time averaging. This conclusion does not follow from pointwise finiteness immediately. In other words, the uniform bound with respect to the time distribution and the endpoint integrability are essential. Moreover, $p<d+2\alpha$ is quite easy to satisfy in practice because $d$ is much larger than 2 in many applications. Then, the correction term is also studied in the next proposition. The detailed proof is given in Appendix~\ref{app:correction-moments-proof}.

\begin{proposition}[Square integrability of the endpoint correction]
\label{prop:correction-square-integrability}
Under the assumptions of Proposition~\ref{prop:bridge-target-moments} on the interval $I$, fix the endpoint pair $(x_0,y)$. There exists a finite constant $A$, independent of $t\in I$ and $x\in\R^d$, such that
\begin{equation}
 \|C_t(x;x_0,y)\|\le A(1+\|x\|).
 \label{eq:correction-linear-growth}
\end{equation}

Then, if $d+2\alpha>2$, for every probability measure $\lambda_I$ on $I$, we have
\begin{equation}
 \E_{t\sim\lambda_I}\E_{X_t\sim q_t^{x_0,y}}
 \|C_t(X_t;x_0,y)\|^2<\infty.
 \label{eq:correction-time-second-moment}
\end{equation}
Besides, for any fixed $0<\delta\le1$, the same square-integrability conclusion holds for the truncated target $C_{t,\delta}$ defined in Remark~2.
\end{proposition}

\textbf{Remark 3:} We emphasize that it is of course valid to directly regress the sum $D_t(X_t,X_0)+C_{t,\delta}(X_t;X_0,Y)$ via only one network in both theoretical and practical aspects. For example, alternatively, a single network $g_\psi(t,x,y)\in\R^d$ with parameters $\psi$, can regress the sum $D_t(x,x_0)+C_{t,\delta}(x;x_0,y)$. In this formulation, the learned velocity equals $\hat u_t(x,y)=b_t(x)-\gamma_t^\alpha g_\psi(t,x,y)$. The reason for decomposing this sum into $D_t$ and $C_{t,\delta}$ is only to provide more underlying insights to understand the difference between L\'{e}vy bridge models and unconditional L\'{e}vy generative models.

\subsection{Correction-target computation}
Here, we discuss how to obtain the training target of the correction term. Its integral definition \eqref{eq:bridge-correction} is rather complicated to numerically evaluate since it involves a $d$-dimensional jump integral and a one-dimensional segment integral. Thus, Monte Carlo estimation is also inefficient especially when $d$ is relatively large. In the following, we demonstrate that the integral can be converted into an at most four-dimensional integral. The reduction mainly relies on isotropy of both transitions and the scalar multiplier $m_{t,T}$. Let $g_{d,\alpha,\tau}:[0,\infty)\to(0,\infty)$ denote the radial density defined by
\begin{equation}
 G_{\alpha,\tau}(v)=g_{d,\alpha,\tau}(\|v\|),\qquad
 g_{d,\alpha,\tau}(r)=\tau^{-d}g_{d,\alpha,1}(r/\tau).
 \label{eq:correction-radial-profile}
\end{equation}
This is the value of the $d$-dimensional density at radius $r$. For fixed $(t,x,x_0,y)$, define
\begin{equation}
 a=x-m_tx_0,\qquad b=y-m_{t,T}x,\qquad
 E=\operatorname{span}\{a,b\},\qquad k=\dim E\le2.
 \label{eq:correction-residual-subspace}
\end{equation}
For $k>0$, choose a $d\times k$ matrix $U$ whose columns form an orthonormal basis of $E$. Set $A=U^\top a$, $B=U^\top b$ and $\ell=d-k$. Then, the following proposition can be obtained.

\begin{proposition}[Low-dimensional correction evaluation]
\label{prop:correction-dimension-reduction}
Under the principal-value assumptions of \eqref{eq:bridge-correction}, $C_t(x;x_0,y)\in E$. For $k=0$, the correction is zero. For $k>0$, $u\in\R^k$, $\rho\ge0$ and $0\le\vartheta\le1$, we define
\begin{align}
 \mathfrak B_t(u,\rho,\vartheta)
 &:=\frac{g_{d,\alpha,\tau_t}
    (\sqrt{\|A-\vartheta u\|^2+\vartheta^2\rho^2})}
          {g_{d,\alpha,\tau_t}(\|a\|)}\nonumber\\
 &\quad\times\left[
 \frac{g_{d,\alpha,\tau_{t,T}}
   (\sqrt{\|B-m_{t,T}(1-\vartheta)u\|^2+
           m_{t,T}^2(1-\vartheta)^2\rho^2})}
      {g_{d,\alpha,\tau_{t,T}}(\|b\|)}-1\right].
 \label{eq:correction-reduced-ratio}
\end{align}
Let $0<\delta<R$, and let $C_{t,\delta,R}$ denote \eqref{eq:bridge-correction} restricted to $\delta<\|z\|<R$. Set
$\mathcal A_{\delta,R}=\{(u,\rho)\in\R^k\times[0,\infty):\delta^2<\|u\|^2+\rho^2<R^2\}$.
If $\ell\ge1$, then
\begin{align}
 C_{t,\delta,R}=-\frac{c_{d,\alpha}\omega_{\ell-1}}2 U\int_0^1\!\int_{\mathcal A_{\delta,R}}\frac{u\,[\mathfrak B_t(u,\rho,\vartheta)-\mathfrak B_t(-u,\rho,\vartheta)]}{(\|u\|^2+\rho^2)^{(d+\alpha)/2}}\rho^{\ell-1}\,du\,d\rho\,d\vartheta,
 \label{eq:correction-reduced-integral}
\end{align}
where $\omega_{\ell-1}=2\pi^{\ell/2}/\Gamma(\ell/2)$ is the area of the unit sphere in $\R^\ell$, $\Gamma$ is the Gamma function, and $c_{d,\alpha}$ is the constant in $\nu_\alpha(dz)=c_{d,\alpha}\|z\|^{-d-\alpha}dz$. If $\ell=0$, there is no orthogonal radius or sphere factor, and the formula is
\begin{align}
 C_{t,\delta,R}=-\frac{c_{d,\alpha}}2 U\int_0^1\!\int_{\delta<\|u\|<R}\frac{u\,[\mathfrak B_t(u,0,\vartheta)-\mathfrak B_t(-u,0,\vartheta)]}{\|u\|^{d+\alpha}}\,du\,d\vartheta.
 \label{eq:correction-full-rank-integral}
\end{align}
The untruncated correction is the limit as $\delta\downarrow0$ and $R\uparrow\infty$. At most $k+2\le4$ scalar integration variables are required when $\ell\ge1$, and $k+1\le3$ when $\ell=0$.
\end{proposition}

The proof and discussions for special cases are given in Appendix~\ref{app:correction-reduction-proof}. This reduction holds for all $0<\alpha<2$ and for time-dependent scalar physical drift $\beta(t)$ through $m_t,m_{t,T}$ and the transition scales. The most important function of the above proposition is making the number of integration variables independent of $d$.

\subsection{Algorithms}
\label{sec:sampling}
With the previous analysis, the training algorithm is given in Algorithm \ref{alg:training}, and the deterministic sampling algorithm is summarized in Algorithm \ref{alg:ode}. To avoid the singularity at the endpoint, we introduce the time cutoff $\ebd$ and thus, the reverse sampling based on outputs of networks should be started from $t=T-\ebd$ instead of $T$. For a small $\ebd$, the simplest way is to directly approximate $X_{T-\ebd}$ by the observed endpoint $y$ and perform the reverse sampling. To obtain the final recovered data sample, we can utilize the velocity at $t=\varepsilon_0$ and perform the final reverse step to obtain $\hat{X}_{0}$ from $\hat{X}_{\varepsilon_0}$. The weight $\omega_t$ in Algorithm~\ref{alg:training} converts sampling from the reference transition to sampling from the paired bridge due to $q_t^{x_0,y}(x)=\omega_t r_{0,t}(x_0,x)$. If $x$ is sampled directly from $q_t^{x_0,y}$, the weight is omitted.

\begin{algorithm}[H]
\caption{Training algorithm}
\label{alg:training}
\begin{algorithmic}[1]
\Require paired dataset, weight $\lambda_{\rm corr}>0$, time cutoffs $\varepsilon_0,\ebd>0$
\Repeat
    \State sample $(x_0,y)$, $t\in[\varepsilon_0,T-\ebd]$ and $x\sim r_{0,t}(x_0,\cdot)$
    \State compute $\omega_t=h_t^y(x)/h_0^y(x_0)$ and the analytic DSM label $D_t(x,x_0)$
    \State compute a correction label $\widehat C_t$ approximating the paired correction in Proposition \ref{prop:correction-dimension-reduction}
    \If{two networks are used}
        \State minimize $\omega_t[\|s_\theta-D_t\|^2+\lambda_{\rm corr}\|c_\phi-\widehat C_t\|^2]$
    \Else
        \State minimize $\omega_t\|g_\psi(t,x,y)-[D_t(x,x_0)+\widehat C_t]\|^2$
    \EndIf
\Until{convergence}
\end{algorithmic}
\end{algorithm}

\begin{algorithm}[H]
\caption{Sampling algorithm}
\label{alg:ode}
\begin{algorithmic}[1]
\Require condition $y$, boundary truncation $\ebd$, grid $T-\ebd=t_K>\cdots>t_0=\varepsilon_0$ with $K$ steps, learned velocity $\hat u$
\State sample $Z_{t_K}\sim \hat q_{T-\ebd}^{y}$
\For{$n=K,K-1,\ldots,1$}
    \State $Z_{t_{n-1}}\gets\textsc{ODEStep}(Z_{t_n},\hat u(\cdot,\cdot,y),t_n,t_{n-1})$
\EndFor
\State obtain $Z_0$ from $Z_{\varepsilon_0}$ via final step with velocity at $t_{\epsilon_0}$
\State \Return $Z_0$
\end{algorithmic}
\end{algorithm}

\section{Theoretical results}
\label{sec:theory}
\subsection{Relation to existing models}
Two special cases are immediate and need no proof. If the jump measure vanishes, \eqref{eq:ordered-bridge-velocity} becomes the usual Brownian bridge velocity $b+\frac12a(\nabla\log h-\nabla\log f)$.  If $h\equiv1$, Corollary~\ref{prop:ordered-reductions} gives the ordinary LIM fractional score. They also demonstrate that our method is a generalization of LIM and DDBM. We focus below on facts that change the model class.

\begin{proposition}[Conditioning changes the nonlocal operator]
\label{prop:noncommutation}
For a nonconstant positive $h$ and a translation-invariant stable kernel, the conditioned generator generally cannot be written as the original fractional Laplacian plus a local drift depending only on $\nabla\log h$.  Equivalently, there exists no local vector field $c_h(x)$ such that for all $\phi\in C_c^2$,
\begin{equation}
 \int[\phi(x+z)-\phi(x)-\chi(z)\cdot\nabla\phi(x)]
 \frac{h(x+z)}{h(x)}\nu( d z)
 =-(-\Delta)^{\alpha/2}\phi(x)+c_h(x)\cdot\nabla\phi(x).
 \label{eq:noncommutation}
\end{equation}

The exception is the Brownian limit or degenerate classes of $h$ and $\nu$ for which the kernel ratio leaves the jump operator unchanged.
\end{proposition}

See Appendix \ref{app:nonlocal-proof} for the proof, which uses test functions supported away from the current state.  Such a function and all of its derivatives vanish at $x$, so no local drift can detect it, whereas a nonlocal jump operator can. This separates the obstruction from mere failure of a convenient product rule.

\subsection{Small jump diffusion approximation}
We next consider a diffusion approximation in which individual jumps become smaller while their accumulated covariance remains nonzero, which establishes the relation between L\'{e}vy bridge and Brownian bridge in an asymptotic sense.
\begin{theorem}[Small jump limit with finite covariance]
\label{thm:small-jump-limit}
Let $k_\varepsilon(z)$ be symmetric nonnegative kernels supported on $\|z\|\leq r_\varepsilon$, where $r_\varepsilon\downarrow0$. Assume $A_\varepsilon:=\int zz^\top k_\varepsilon(z) d z\rightarrow A$ and $\int\|z\|^3k_\varepsilon(z) d z\rightarrow0$. Let $k_\varepsilon^h(x,z):=k_\varepsilon(z)h(x+z)/h(x)$. Suppose $h$ and $q$ are positive and $C^3$ with the required derivatives bounded on a neighborhood of the point of evaluation. Then, we have $J_{q,k_\varepsilon^h}(x)/q(x)=A\nabla\log h(x)-\frac12A\nabla\log q(x)+o(1)$. Consequently, the jump contribution reduces to the probability flow of a Brownian bridge with covariance $A$ at the marginal flow level.
\end{theorem}

See Appendix \ref{app:small-jump-proof} for the proof. Notice that Theorem \ref{thm:small-jump-limit} does not take $\alpha\rightarrow2$ within the strictly stable family. Instead, it considers an independent family of finite-covariance jump kernels whose jump radii vanish while their accumulated covariance converges to a nonzero matrix. Under this diffusion scaling, the ordered segment current converges to the probability flow velocity of a Brownian bridge. This establishes structural consistency with the DDBM probability flow under a finite-covariance diffusion approximation. The term $A\nabla\log h$ comes from the endpoint-dependent change of jump rates, while $-\frac12A\nabla\log q$ comes from turning diffusion of the density into deterministic probability flow.

\subsection{Sampling error bounds}

Set $H:=T-\ebd$. Thus, $I=[\varepsilon_0,H]$, with $\varepsilon_0>0$ and $\varepsilon_0+\ebd<T$. Let $u_t(\cdot,y)$ be an exact probability flow velocity for the mixture marginal $\bar q_t^y$ on $I$. Let $\hat X_t$ denote the continuous-time trajectory obtained by integrating the learned velocity $\hat u_t$ backward from $\hat X_H\sim\hat q_H^y$. Define $\varepsilon_{\rm init}:=W_2(\hat q_H^y,\bar q_H^y)$ and $\varepsilon_{\rm model}:=\int_{\varepsilon_0}^H (\E\|\hat u_t(\hat X_t,y)-u_t(\hat X_t,y)\|^2)^{1/2} d t$ where $W_2$ denotes the 2-Wasserstein distance. In this subsection, $u_t(x,y)$ is the data-mixture velocity; the fixed-pair velocity retains the notation $u_t(x;x_0,y)$. Thus, $\varepsilon_{\rm model}$ is a trajectory error under the learned flow. Then, the error bound is established in the following theorem.

\begin{theorem}[Error propagation for the backward bridge ODE]
\label{thm:end-to-end}
Assume: (1) $u_t$ is $L_t$-Lipschitz in space with $\int_{\varepsilon_0}^H L_t d t<\infty$; (2) the exact and approximate boundary laws have finite second moments and both exact and approximate flows remain in $L^2$ on $I$, with $\varepsilon_{\rm model}<\infty$; and (3) the order-$p$ solver using $K$ steps on $I$ has root mean square (RMS) global error at most $C_{\rm ode}K^{-p}$. Let $\hat q_{\varepsilon_0}^y$ be the law of the numerical output. Then
\begin{equation}
 W_2(\hat q_{\varepsilon_0}^y,\bar q_{\varepsilon_0}^y)
 \leq C_I\big(
 \varepsilon_{\rm init}+\varepsilon_{\rm model}+K^{-p}\big),
 \label{eq:simple-sampling-rate}
\end{equation}
where $C_I$ depends on $\exp(\int_{\varepsilon_0}^H L_t d t)$ and the solver constant, but not on $K$. In particular, with the exact boundary law and exact velocity, we have $W_2(\hat q_{\varepsilon_0}^y,\bar q_{\varepsilon_0}^y)=O(K^{-p})$.
\end{theorem}

See Appendix \ref{app:end-to-end-proof} for proofs. It should be remarked that in \cite{yoon2023levy}, the authors proved that the error bounds of the LIM inverse sampler are $\mathcal{O}(\Delta t)$ where $\Delta t$ denotes the sampling time step. This is because the analysis assumes that the stable noise regression is accurate and the error is only introduced by the ODE sampler. Nevertheless, Theorem \ref{thm:end-to-end} is a stability estimate that propagates the boundary initialization error, the prescribed velocity approximation error, and the numerical ODE error to the generated distribution. Excluding the first two parts, our conclusion will be consistent with \cite{yoon2023levy}, because for a first-order solver on a regular grid, $K^{-1}$ is proportional to the time step.

\section{Related Work}
\label{sec:related-work}

\paragraph{Diffusion models and learned probability flows.}
Diffusion-based generative models have been studied extensively. DDPM learns Gaussian denoising transitions through a weighted variational objective, which is closely related to the denoising score matching framework~\cite{vincent2011connection,ho2020ddpm}. Another popular one is the score-based model formulated by differential equations. It describes both reverse stochastic dynamics and a deterministic probability-flow ODE~\cite{song2021score}. Based on this, multiple modified versions are developed~\cite{nichol2021improved,karras2022edm}. Flow-based methods instead regress conditional velocities associated with a chosen probability path, including Gaussian diffusion paths and interpolation-based paths~\cite{lipman2023flow,liu2023rectified,albergo2023interpolants}. These frameworks show that deterministic sampling is not specific to a particular reference process. Their numerical and statistical behavior also depends on the chosen path, training parameterization and discretization. Therefore, sharing an ODE sampler does not make two methods equivalent. Our work retains conditional regression but derives its velocity from an endpoint-conditioned stable reference.

\paragraph{Gaussian bridges for conditional generation and restoration.}
DDBM learns denoising diffusion bridges between paired endpoint distributions and provides a common conditional framework for image-to-image tasks~\cite{zhou2024ddbm}. GOUB investigates the case in which the forward dynamics form a generalized Ornstein--Uhlenbeck process~\cite{yue2024goub}. These methods still apply the hard endpoint constraints. UniDB formulates a more general family through stochastic optimal control, with a finite terminal penalty that recovers hard endpoint constraints in an appropriate limit~\cite{zhu2025unidb}. Soft denoising diffusion bridge models (SDDBMs) regularize terminal constraints by prescribing a non-degenerate terminal marginal~\cite{qi2026sddbm}. Compared to a hard restriction, a soft version usually exhibits better flexibility. Diffusion bridge implicit models address accelerated sampling within diffusion-bridge constructions~\cite{zheng2025dbim}, which is similar to DDIM~\cite{song2021ddim}. These contributions and performance improvements motivate us to build up the bridge model for a Levy process.

\paragraph{Prescribed endpoint pairs versus Schr\"odinger bridges.}
When the coupling/joint distribution of start points and endpoints is unknown, the Schr\"odinger problem should be considered, which optimizes a path measure relative to a reference under endpoint marginal constraints~\cite{leonard2014survey}. Compared to \cite{zhou2024ddbm,yue2024goub,qi2026sddbm}, endpoint coupling in Schr\"odinger bridge problems is also a part of the optimized objective. Diffusion Schr\"odinger bridges apply this perspective to generative modeling with Gaussian references~\cite{de2021dsb}. Our paired setting specifies the endpoint coupling through the training data, leaving the intermediate transport and its learned current to be constructed. Thus the present method is not an algorithm for solving the general unpaired jump Schr\"odinger problem. We leave the more general extension as an important future direction.

\paragraph{Generative models with stable and jump perturbations.}
All previous Gaussian diffusion/bridge generative models are driven by the Wiener dynamics. In \cite{yoon2023levy}, LIM introduces isotropic stable perturbations and fractional denoising score matching, and develops reverse sampling constructions. Later sampling work studies alternative schemes for L\'{e}vy--It\^o diffusion models~\cite{popov2025improved}. Denoising L\'{e}vy probabilistic models adapt the discrete denoising framework to heavy-tailed perturbations~\cite{shariatian2025dlpm}, while jump-diffusion generation utilizes the generalized scores~\cite{baule2025jump}. Huang et al. develop nonlocal score functions and deterministic particle flows for nonlinear L\'{e}vy--Fokker--Planck equations \cite{huang2024levyscore}. These works supply important alternatives to Gaussian noising and showcase that the non-Gaussian dynamics are able to achieve a better mode coverage for dataset distributions. Based on these observations, we hope to combine stable perturbations with endpoint-conditioned transport.

\section{Experiments}
\label{sec:experiments}

In this section, we conduct several numerical experiments to validate the performance of our Levy bridge models. First, we utilize the CIFAR-10 dataset to perform the image denoising tasks under various noise scaling levels. Then, the inpainting tasks are conducted based on the CelebA and AFHQ datasets at $64\times64$ resolution, denoted CelebA-64 and AFHQ-64, and several popular generative models are compared. Finally, performance validations with fewer reverse sampling steps and various $\alpha$ are conducted. Detailed experimental setups, correction quadrature settings and qualitative comparisons are provided in Appendix~\ref{app:additional experimental results}. Note that for all experiments, we utilize two networks to separately regress $D_t$ and $C_{t,\delta}$ and we set $\lambda_{\text{corr}}=1$.

\subsection{Image denoising based on CIFAR-10}

We evaluate CIFAR-10 image denoising with Gaussian observation noise at scales $\sigma\in\{0.36,0.6,1\}$, using PSNR, SSIM and LPIPS. Implementation and evaluation details are given in Appendix~\ref{app:cifar-setup}, and qualitative comparisons in Appendix~\ref{app:cifar-qualitative}. Table~\ref{tab:experiment 2} reports the quantitative results. The comparison baselines include denoising diffusion probabilistic models (DDPM)~\cite{ho2020ddpm}, flow matching (FM)~\cite{lipman2023flow}, LIM~\cite{yoon2023levy}, DDBM~\cite{zhou2024ddbm}, generalized Ornstein--Uhlenbeck bridges (GOUB)~\cite{yue2024goub}, and the unified diffusion bridge (UniDB) framework~\cite{zhu2025unidb}. We sample 256 figures under each random seed for quantitative evaluations and 5 random seeds are utilized. It can be seen that our method achieves a better performance under various configurations and metrics. As the combination of diffusion bridge models and Levy-driven generative models, these results demonstrate the reconstruction benefits of the proposed stable bridge in the denoising settings.

\begin{table}[H]
\color{black}
\hypersetup{citecolor=black,linkcolor=black,urlcolor=black}
\captionsetup{font={small,color=black},labelfont={color=black}}
\centering
\caption{Quantitative comparisons of image denoising on CIFAR-10.}
\label{tab:experiment 2}
\resizebox{\linewidth}{!}{\begin{tabular}{lccccccccc}
\toprule
Noise scale & Metric & Proposed & DDPM(SDE) & DDPM(ODE) & FM & LIM & DDBM(ODE) & GOUB(SDE) & UniDB(SDE) \\
\midrule
\multirow{3}{*}{$\sigma=0.36$} & PSNR $\uparrow$ & \textbf{25.07} & 22.26 & 22.88 & 22.91 & 23.11 & 23.85 & 22.15 & 22.17 \\
 & SSIM $\uparrow$ & \textbf{0.9308} & 0.8874 & 0.8984 & 0.8969 & 0.9013 & 0.9144 & 0.8789 & 0.8795 \\
 & LPIPS $\downarrow$ & \textbf{0.0213} & 0.0346 & 0.0298 & 0.0257 & 0.0286 & 0.0235 & 0.0269 & 0.0264 \\
\midrule
\multirow{3}{*}{$\sigma=0.6$} & PSNR $\uparrow$ & \textbf{22.67} & 20.01 & 20.52 & 20.48 & 20.58 & 20.83 & 20.04 & 20.15 \\
 & SSIM $\uparrow$ & \textbf{0.8891} & 0.8278 & 0.8390 & 0.8339 & 0.8382 & 0.8457 & 0.8191 & 0.8214 \\
 & LPIPS $\downarrow$ & \textbf{0.0379} & 0.0534 & 0.0482 & 0.0442 & 0.0454 & 0.0424 & 0.0448 & 0.0442 \\
\midrule
\multirow{3}{*}{$\sigma=1$} & PSNR $\uparrow$ & \textbf{20.09} & 18.02 & 18.33 & 18.20 & 18.29 & 18.28 & 18.00 & 18.23 \\
 & SSIM $\uparrow$ & \textbf{0.8372} & 0.7481 & 0.7564 & 0.7485 & 0.7547 & 0.7578 & 0.7394 & 0.7454 \\
 & LPIPS $\downarrow$ & \textbf{0.0588} & 0.0729 & 0.0683 & 0.0689 & 0.0693 & 0.0694 & 0.0706 & 0.0684 \\
\bottomrule
\end{tabular}}
\end{table}

\subsection{Inpainting based on CelebA-64 and AFHQ-64}

We evaluate $64\times64$ image inpainting on CelebA-64 and AFHQ-64 with randomly positioned narrow-stroke masks. Tables~\ref{tab:experiment 3} and \ref{tab:experiment 4} report missing- and visible-region performance. Observation, mask and training configurations are detailed in Appendix~\ref{app:inpainting-setup}, and qualitative comparisons in Appendix~\ref{app:inpainting-qualitative}. On CelebA-64 and AFHQ-64, our method achieves the highest missing-region PSNR and SSIM and the lowest missing-region LPIPS among the tested models. Specifically, its missing-region PSNR separately exceeds the strongest baseline by 0.96 dB on CelebA-64 and 1.41 dB on AFHQ-64. In the visible region, our method has the highest SSIM and the lowest LPIPS. As for the visible region, DDBM and FM achieve the highest visible-region PSNR on CelebA-64 and AFHQ-64, respectively. Nevertheless, note that the visible pixels are already observed, so this performance gain is less important because the main goal of inpainting is to restore the missing region.

\begin{table}[H]
\color{black}
\hypersetup{citecolor=black,linkcolor=black,urlcolor=black}
\captionsetup{font={small,color=black},labelfont={color=black}}
\centering
\caption{Quantitative comparisons of masked regions of inpainting by multiple generative models on CelebA-64 and AFHQ-64 datasets.}
\label{tab:experiment 3}
\resizebox{\linewidth}{!}{\begin{tabular}{lccccccccc}
\toprule
Dataset& Metrics & Proposed & DDPM(SDE)&DDPM(ODE)&FM&LIM&DDBM(ODE)&GOUB(SDE)&UniDB(SDE) \\
\midrule
\multirow{3}{*}{CelebA-64}&PSNR $\uparrow$&\textbf{28.79}&27.47&27.62&25.91&27.12&27.83&25.89&26.03\\
&SSIM $\uparrow$&\textbf{0.9780}&0.9719&0.9726&0.9602&0.9712&0.9745&0.9408&0.9479\\
&LPIPS $\downarrow$&\textbf{0.00693}&0.00902&0.00846&0.00901&0.00851&0.00695&0.01083&0.00934\\
\midrule
\multirow{3}{*}{AFHQ-64}&PSNR $\uparrow$&\textbf{26.98}&25.34&25.47&23.98&24.81&25.57&23.87&23.65\\
&SSIM $\uparrow$&\textbf{0.9658}&0.9548&0.9544&0.9372&0.9472&0.9550&0.9309&0.9288\\
&LPIPS $\downarrow$&\textbf{0.01473}&0.02021&0.01911&0.01937&0.01976&0.01546&0.02150&0.02239\\
\bottomrule
\end{tabular}}
\end{table}

\begin{table}[H]
\color{black}
\hypersetup{citecolor=black,linkcolor=black,urlcolor=black}
\captionsetup{font={small,color=black},labelfont={color=black}}
\centering
\caption{Quantitative comparisons of visible regions of inpainting by multiple generative models on CelebA-64 and AFHQ-64 datasets.}
\label{tab:experiment 4}
\resizebox{\linewidth}{!}{\begin{tabular}{lccccccccc}
\toprule
Dataset& Metrics & Proposed & DDPM(SDE)&DDPM(ODE)&FM&LIM&DDBM(ODE)&GOUB(SDE)&UniDB(SDE) \\
\midrule
\multirow{3}{*}{CelebA-64}&PSNR $\uparrow$&44.20&42.83&42.85&45.81&45.61&\textbf{46.11}&36.66&37.25\\
&SSIM $\uparrow$&\textbf{0.9887}&0.9854&0.9858&0.9798&0.9856&0.9878&0.9587&0.9659\\
&LPIPS $\downarrow$&\textbf{0.00607}&0.00812&0.00774&0.00816&0.00774&0.00614&0.01119&0.00932\\
\midrule
\multirow{3}{*}{AFHQ-64}&PSNR $\uparrow$&43.43&43.04&43.07&\textbf{46.81}&45.46&46.06&37.67&37.44\\
&SSIM $\uparrow$&\textbf{0.9836}&0.9772&0.9780&0.9690&0.9752&0.9793&0.9599&0.9587\\
&LPIPS $\downarrow$&\textbf{0.01307}&0.01861&0.01717&0.01782&0.01796&0.01385&0.02114&0.02211\\
\bottomrule
\end{tabular}}
\end{table}

\subsection{Sampling quality with fewer steps and different $\alpha$}
It has been shown that LIM supports a smaller number of reverse-sampling steps without introducing considerable performance deterioration \cite{yoon2023levy}. Since our Levy bridge model also contains nonlocal jumps, we investigate whether the proposed model maintains reconstruction quality with fewer sampling steps. Here, we use the AFHQ dataset and the corresponding settings. In previous experiments, we set the number of ODE steps to 100. In Table \ref{tab:experiment 5}, PSNR comparisons with fewer steps are presented. We observe that the masked-region PSNR decreases by at most 0.16 dB when the number of steps is reduced from 100 to 10. The performance degradation of LIM is also small, which is consistent with the above discussions. These results demonstrate the robustness of the proposed model to reduced sampling budgets under the evaluated configurations.

\begin{table}[H]
\color{black}
\hypersetup{citecolor=black,linkcolor=black,urlcolor=black}
\captionsetup{font={small,color=black},labelfont={color=black}}
\centering
\caption{PSNR comparisons of sampling performance with fewer steps based on the AFHQ-64 dataset.}
\label{tab:experiment 5}
\setlength{\tabcolsep}{4.43000pt}
\resizebox{\linewidth}{!}{\begin{tabular}{ccccccccc}
\toprule
Step number & Proposed & DDPM(SDE)&DDPM(ODE)&FM&LIM&DDBM(ODE)&GOUB(SDE)&UniDB(SDE) \\
\midrule
100 & \textbf{26.98} & 25.35 & 25.39 & 23.65 & 24.73 & 24.75 & 23.67 & 23.59 \\
50  & \textbf{26.97} & 25.30 & 25.35 & 23.59 & 24.71 & 24.35 & 22.99 & 23.24 \\
20  & \textbf{26.93} & 25.17 & 25.26 & 23.37 & 24.66 & 22.93 & 20.56 & 21.57 \\
10  & \textbf{26.82} & 24.56 & 25.02 & 22.57 & 24.30 & 19.99 & 16.69 & 18.51 \\
\bottomrule
\end{tabular}}
\end{table}

Finally, we examine the influence of $\alpha$ on performance. We consider $\alpha\in\{1.2,1.5,1.8\}$ and fix all other parameters. All previous experimental settings are tested and the corresponding PSNR results are presented in Table \ref{tab:experiment 6}. PSNR increases monotonically with $\alpha$ in all five settings. Increasing $\alpha$ from $1.2$ to $1.8$ gives gains ranging from $0.29$ to $1.36$ dB. This trend is consistent with the faster tail decay of a stable reference at larger $\alpha$. In addition, this phenomenon implies that for considered experiments, $\alpha=1.8$ achieve a tradeoff between jumps and stability. On one hand, extreme perturbations become less frequent, which can ease field regression and reduce large reconstruction errors. On another hand, some jump activities still remains to facilitate mode converage and introduce the performance improvement. The optimized $\alpha$ may vary and needs to be determined for specific tasks.

\begin{table}[H]
\color{black}
\hypersetup{citecolor=black,linkcolor=black,urlcolor=black}
\captionsetup{font={small,color=black},labelfont={color=black}}
\centering
\caption{PSNR comparisons of sampling performance with various $\alpha$.}
\label{tab:experiment 6}
\setlength{\tabcolsep}{4.43000pt}
\resizebox{\linewidth}{!}{\begin{tabular}{cccccc}
\toprule
$\alpha$ & Denoising, $\sigma=0.36$&Denoising, $\sigma=0.6$&Denoising, $\sigma=1$&Inpainting-CelebA&Inpainting-AFHQ \\
\midrule
1.2 & 24.64& 22.38& 19.73& 27.77&25.62 \\
1.5 & 24.89& 22.53& 19.98& 28.42&26.49 \\
1.8 & 25.07& 22.67& 20.09& 28.79&26.98 \\
\bottomrule
\end{tabular}}
\end{table}

\section{Conclusions}
\label{sec:conclusion}
In this paper, we studied the L\'{e}vy bridge generative model with the hard endpoint constraint. To implement the inverse sampling, we developed the ordered bridge fractional score containing not only the marginal density ratio but also the direction information. We demonstrated that the complete velocity admits the decomposition into the conventional fractional score and the bridge correction, and the correction remains learnable through conditional regression. The L\'{e}vy bridge generative model was utilized in several numerical experiments, such as image denoising and inpainting. Results showcased that our algorithm achieved competitive or improved performance across the evaluated tasks with various metrics. Furthermore, it was shown that our method admits the smallest performance deterioration of reverse sampling with fewer steps. Finally, the detailed future directions can be found in Appendix \ref{app:future direction}, where we discuss model settings and sampling algorithms.

\clearpage
\appendices
\renewcommand{\thesubsection}{\thesection.\arabic{subsection}}
\renewcommand{\thesubsubsection}{\thesubsection.\arabic{subsubsection}}

\section*{Appendix}
\noindent\textbf{Appendix \ref{app:proofs}. Detailed Proofs and Derivations}
\begin{itemize}
    \item \ref{app:soft-transition-proof} Proof of Proposition~\ref{prop:Conditioned marginal of X_t}
    \item \ref{app:stable-denoising-proof} Proof of Proposition~\ref{prop:stable-denoising}
    \item \ref{app:doob-proof} Proof of Proposition~\ref{prop:doob-generator}
    \item \ref{app:known-current} Derivation of \eqref{eq:segment-current}--\eqref{eq:flux-identity}
    \item \ref{app:velocity-derivation} Derivation of \eqref{eq:ordered-bridge-velocity}
    \item \ref{app:bilinear-proof} Proof of Theorem~\ref{thm:bilinear-identity}
    \item \ref{app:bridge-flow-proof} Proof of Corollary~\ref{thm:stable-bridge-flow}
    \item \ref{app:orientation-proof} Proof of Proposition~\ref{prop:orientation}
    \item \ref{app:conditional-regression-proof} Proof of Theorem~\ref{theorem_1}
    \item \ref{app:moments-proof} Proof of Proposition~\ref{prop:bridge-target-moments}
    \item \ref{app:correction-moments-proof} Proof of Proposition~\ref{prop:correction-square-integrability}
    \item \ref{app:correction-reduction-proof} Derivation of Proposition~\ref{prop:correction-dimension-reduction}
    \item \ref{app:nonlocal-proof} Proof of Proposition~\ref{prop:noncommutation}
    \item \ref{app:small-jump-proof} Proof of Theorem~\ref{thm:small-jump-limit}
    \item \ref{app:end-to-end-proof} Proof of Theorem~\ref{thm:end-to-end}
\end{itemize}

\noindent\textbf{Appendix \ref{app:future direction}. Future Directions}

\noindent\textbf{Appendix \ref{app:additional experimental results}. Additional Experimental Results}

\vfill
\clearpage

\section{Proofs and Derivations}
\label{app:proofs}
\renewcommand{\thesubsection}{\thesection.\arabic{subsection}}
\renewcommand{\thesubsectiondis}{\thesection.\arabic{subsection}.}
\renewcommand{\thesubsubsection}{\thesubsection.\arabic{subsubsection}}

We herein provide detailed proofs and derivations of the main results for the reader's reference.
\subsection{Proof of Proposition~\ref{prop:Conditioned marginal of X_t}}
\label{app:soft-transition-proof}

Let $\cR_{s,x}$ be the reference path law started at $(s,x)$ and $\cQ_{s,x}^y$ its reweighting by $g_y(X_T)/h_s^y(x)$. For any measurable set $B$ and $s<t<T$, the definition of the reweighted path measure yields
\begin{align}
 \cQ_{s,x}^y(X_t\in B)
 &=\frac{1}{h_s^y(x)}
 \E_{\cR_{s,x}}[\1_{\{X_t\in B\}}g_y(X_T)]\nonumber\\
 &=\frac{1}{h_s^y(x)}
 \int_B r_{s,t}(x,z)\E_{\cR}[g_y(X_T)| X_t=z] d z\nonumber\\
 &=\int_B r_{s,t}(x,z)\frac{h_t^y(z)}{h_s^y(x)} d z.
 \label{eq:soft-transition-proof}
\end{align}

The second equality uses the Markov property and the last follows from \eqref{eq:h-potential}. Taking $B=\R^d$ corresponds to the normalization factor because the left-hand side (LHS) equals one.

\subsection{Proof of Proposition~\ref{prop:stable-denoising}}
\label{app:stable-denoising-proof}

Define the Fourier transform $\mathcal F[p]=\hat p$ by the convention $\hat p(\xi)=\int e^{-i\xi^\top x}p(x) d x$. For the centered stable density $G_{\alpha,\tau}$, we have
\begin{equation}
 \nabla_\xi\hat G_{\alpha,\tau}(\xi)
 =-\alpha\tau^\alpha\xi\|\xi\|^{\alpha-2}
 \hat G_{\alpha,\tau}(\xi).
\end{equation}

Based on $\mathcal F[xG](\xi)=i\nabla_\xi\hat G(\xi)$,
\begin{equation}
 \mathcal F[(-\Delta)^{(\alpha-2)/2}\nabla G](\xi)
 =i\xi\|\xi\|^{\alpha-2}\hat G(\xi).
\end{equation}

Comparing the above two equations yields the pointwise identity as follows:
\begin{equation}
 (-\Delta)^{(\alpha-2)/2}\nabla G_{\alpha,\tau}(u)
 =-\frac{u}{\alpha\tau^\alpha}G_{\alpha,\tau}(u).
 \label{eq:stable-kernel-score-proof}
\end{equation}

Let $p_0$ be the density of $X_0$. The noisy marginal can be written as
\begin{equation}
 p(x)=\int p_0(x_0)G_{\alpha,\tau}(x-mx_0) d x_0.
\end{equation}

According to \eqref{eq:stable-kernel-score-proof}, we have
\begin{align}
 (-\Delta)^{(\alpha-2)/2}\nabla p(x)
 &=-\frac{1}{\alpha\tau^\alpha}
 \int(x-mx_0)p_0(x_0)G_{\alpha,\tau}(x-mx_0) d x_0.
\end{align}

Finally, Bayes' rule identifies the normalized integrand with the conditional law of $X_0$ given $X=x$, which proves \eqref{eq:stable-denoising-identity}.

\subsection{Proof of Proposition~\ref{prop:doob-generator}}
\label{app:doob-proof}

For small $\Delta>0$, the transformed transition operator is
\begin{align}
 P_{t,t+\Delta}^h\phi(x)
 =\int r_{t,t+\Delta}(x,z)
 \frac{h_{t+\Delta}(z)}{h_t(x)}\phi(z) d z=\frac{1}{h_t(x)}P_{t,t+\Delta}(h_{t+\Delta}\phi)(x).
 \label{eq:proof-semigroup}
\end{align}

Based on the definition of generators, we have $h_{t+\Delta}=h_t+\Delta\partial_t h_t+o(\Delta)$ and
$P_{t,t+\Delta}\psi=\psi+\Delta\mathcal L_t\psi+o(\Delta)$. Hence,
\begin{align}
 P_{t,t+\Delta}^h\phi(x)
 &=\phi(x)+\frac{\Delta}{h_t(x)}
 \big[\mathcal L_t(h_t\phi)(x)+\phi(x)\partial_t h_t(x)\big]
 +o(\Delta).
\end{align}

It can be verified that $h_t$ satisfies the backward Kolmogorov equation, i.e., $(\partial_t+\mathcal L_t)h_t=0$. Then, \eqref{eq:compact-h-generator} is concluded. We now expand the local terms. Note that $b\cdot\nabla(h\phi)-\phi b\cdot\nabla h=hb\cdot\nabla\phi$. For the diffusion term, based on symmetry of $a$,
\begin{align}
 \frac12\operatorname{tr}[a\nabla^2(h\phi)]
 -\frac12\phi\operatorname{tr}[a\nabla^2h]
 &=\frac12h\operatorname{tr}[a\nabla^2\phi]
 +(a\nabla h)\cdot\nabla\phi.
\end{align}

For the jump part, we write $h_+=h(x+z)$ and $\phi_+=\phi(x+z)$. Therefore,
\begin{align}
 h_+\phi_+-h\phi-\chi\cdot\nabla(h\phi)
 -\phi[h_+-h-\chi\cdot\nabla h]=h_+(\phi_+-\phi)-h\chi\cdot\nabla\phi.
 \label{eq:jump-product-expansion}
\end{align}
\begin{align}
 \int\left[\frac{h_+}{h}(\phi_+-\phi)-\chi\cdot\nabla\phi\right]\nu( d z)=\int[\phi_+-\phi-\chi\cdot\nabla\phi]
 \frac{h_+}{h}\nu( d z)+\left\{\int\chi(z)\left[\frac{h_+}{h}-1\right]\nu( d z)\right\}\cdot\nabla\phi.
\end{align}

This identifies \eqref{eq:h-nu} and the last term of \eqref{eq:h-drift}. Combining all terms with manipulations proves the proposition.

\subsection{Derivation of the jump segment-current identity}
\label{app:known-current}

\eqref{eq:master-equation} represents the density gain--loss, but a deterministic probability flow requires a spatial divergence. Here, we first fix a jump displacement $z$ and let $F_z(x):=q_t(x)k_t(x,z)$. To convert this finite difference to the derivative form, we connect its two evaluation points by the straight segment
$x-\vartheta z$, $0\leq\vartheta\leq1$. Based on the fundamental theorem of calculus,
\begin{align}
 F_z(x-z)-F_z(x)=\int_0^1\frac{ d}{ d\vartheta}F_z(x-\vartheta z) d\vartheta=-\int_0^1 z\cdot\nabla F_z(x-\vartheta z) d\vartheta,
 \label{eq:line-ftc}
\end{align}

Since $z$ is constant with respect to $x$, we have
\begin{equation}
 z\cdot\nabla F_z(x-\vartheta z)
 =\nabla\cdot[zF_z(x-\vartheta z)].
 \label{eq:fixed-jump-divergence}
\end{equation}

Substituting \eqref{eq:fixed-jump-divergence} into \eqref{eq:line-ftc} shows that the transfer created by displacement $z$ is the negative divergence of a current spread along the complete jump segment, i.e.,
\begin{equation}
 F_z(x-z)-F_z(x)
 =-\nabla\cdot\left[\int_0^1zF_z(x-\vartheta z) d\vartheta\right].
 \label{eq:single-jump-segment-current}
\end{equation}

\eqref{eq:single-jump-segment-current} indicates: 1) the vector $z$ supplies the transfer direction; 2) $F_z$ supplies the amount of probability leaving the segment origin; 3) the $\vartheta$ integral distributes this transfer along the segment. Integrating over all $z$, we obtain that
\begin{equation}
 J_{q,k}(t,x)
 :=\int_{\R^d}\int_0^1zF_z(x-\vartheta z) d\vartheta d z,
\end{equation}
which is exactly \eqref{eq:segment-current}.  Taking its divergence and using \eqref{eq:single-jump-segment-current} yields
\begin{align}
 -\nabla\cdot J_{q,k}(x)
 &=-\int\int_0^1\nabla\cdot[zF_z(x-\vartheta z)] d\vartheta d z\nonumber\\
 &=\int[F_z(x-z)-F_z(x)] d z\nonumber\\
&=\int[q(x-z)k(x-z,z)-q(x)k(x,z)] d z,
\end{align}
which corresponds to \eqref{eq:flux-identity}.  This segment current is a convenient representative instead of a unique one. In other words, adding any vector field $W$ with $\nabla\cdot W=0$ leaves the gain--loss equation unchanged.

\subsection{Derivation of the complete bridge probability flow velocity}
\label{app:velocity-derivation}

We derive the local and jump contributions separately and then combine their continuity equations. First, for the Doob-transformed process, Proposition~\ref{prop:doob-generator} gives
\begin{align}
 b_t^{h,y}(x)
 &=b_t(x)+a_t\nabla\log h_t^y(x)+\int\chi(z)
 \left[\frac{h_t^y(x+z)}{h_t^y(x)}-1\right]k_t(z) d z,
 \label{eq:velocity-proof-compensated-drift}
\end{align}
\begin{align}
    k_t^{h,y}(x,z)
 &=k_t(z)\frac{h_t^y(x+z)}{h_t^y(x)}.
 \label{eq:velocity-proof-doob-rate}
\end{align}

Note that the segment current \eqref{eq:segment-current} represents the full uncompensated gain--loss operator, so its accompanying local drift is $\bar b_t^{h,y}(x)$. Plugging \eqref{eq:velocity-proof-compensated-drift}--\eqref{eq:velocity-proof-doob-rate} into the definition of $\bar b_t^{h,y}(x)$, we obtain that
\begin{align}
 \bar b_t^{h,y}(x)
 &=b_t(x)+a_t\nabla\log h_t^y(x)
 -\pv\int\chi(z)k_t(z) d z.
 \label{eq:velocity-proof-transport-drift}
\end{align}

The two terms containing
$\chi(z)k_t(z)h_t^y(x+z)/h_t^y(x)$ cancel exactly.  For the symmetric stable reference, $k_t(z)=k_t(-z)$ and $\chi$ is odd. Therefore, the remaining principal value vanishes and
\begin{equation}
 \bar b_t^{h,y}(x)=b_t(x)+a_t\nabla\log h_t^y(x).
 \label{eq:velocity-proof-symmetric-drift}
\end{equation}

Next, we rewrite the Brownian part as a local probability velocity. The local part of the conditioned Fokker--Planck equation is
\begin{equation}
 \partial_tq_t\big|_{\rm loc}
 =-\nabla\cdot(\bar b_t^{h,y}q_t)
 +\frac12\nabla\cdot\nabla\cdot(a_tq_t).
\end{equation}

Since $a_t$ is independent of $x$, we have $\nabla\cdot(a_tq_t)=a_t\nabla q_t$ and
\begin{align}
 \partial_tq_t\big|_{\rm loc}
 &=-\nabla\cdot\left\{q_t\left[
 \bar b_t^{h,y}-\frac12a_t\nabla\log q_t
 \right]\right\}.
 \label{eq:velocity-proof-local-continuity}
\end{align}

For the fixed-endpoint bridge, $q_t=f_t^{x_0}h_t^y/\mathcal Z$ and $\mathcal Z$ is not related to $x$. Thus,
\begin{equation}
 \nabla\log q_t
 =\nabla\log f_t^{x_0}+\nabla\log h_t^y.
\end{equation}

Combining this identity with \eqref{eq:velocity-proof-symmetric-drift} gives $v_t^{\rm loc} =b_t+\frac12a_t(\nabla\log h_t^y-\nabla\log f_t^{x_0})$. Then, the jump current should be divided by the bridge density. \eqref{eq:fh-current} and \eqref{eq:ordered-bridge-score} give
\begin{equation}
 \frac{J_t^{\rm jump}(x)}{q_t(x)}
 =-\gamma_t^\alpha
 \mathcal S_\alpha[f_t^{x_0},h_t^y](x).
 \label{eq:velocity-proof-jump-velocity}
\end{equation}

Since \eqref{eq:flux-identity} says $\partial_tq_t|_{\rm jump}=-\nabla\cdot J_t^{\rm jump}$, its velocity contribution is precisely $J_t^{\rm jump}/q_t$. Combining all terms completes the calculation of the velocity.

\subsection{Proof of Theorem~\ref{thm:bilinear-identity}}
\label{app:bilinear-proof}

 We focus on the unnormalized bridge current and first compute its divergence. To avoid manipulating principal-value terms, fix $\delta>0$ and truncate the stable measure to $\|z\|>\delta$.  Define the unnormalized truncated segment current as follows
\begin{equation}
 \mathcal J_\delta[f,h](x)
 :=\int_{\|z\|>\delta}\int_0^1z
 f(x-\vartheta z)h(x+(1-\vartheta)z)
  d\vartheta\nu_\alpha( d z).
 \label{eq:bilinear-truncated-current}
\end{equation}

\eqref{eq:bilinear-truncated-current} is exactly \eqref{eq:fh-current} after removing the constant $\gamma_t^\alpha/\mathcal Z$.  Let $\mathcal S_{\alpha,\delta}$ denote the ordered score with $\|z\|>\delta$. Under the same truncation, Definition~\ref{def:ordered-score} gives
\begin{equation}
 fh\mathcal S_{\alpha,\delta}[f,h]
 =-\mathcal J_\delta[f,h].
 \label{eq:score-current-proof-relation}
\end{equation}

We apply the calculation \eqref{eq:single-jump-segment-current} to the density $q=fh$ and the kernel $k^h(x,z)=k(z)h(x+z)/h(x)$. The result is
\begin{align}
 -\nabla\cdot\mathcal J_\delta[f,h](x)
 &=\int_{\|z\|>\delta}
 \big[f(x-z)h(x)-f(x)h(x+z)\big]
 \nu_\alpha( d z).
 \label{eq:bilinear-proof-first}
\end{align}

Symmetry of $\nu_\alpha$ permits the substitution $z\mapsto-z$ in the first term. Thus,
\begin{align}
 -\nabla\cdot\mathcal J_\delta[f,h](x)
 &=h(x)\int_{\|z\|>\delta}
 [f(x+z)-f(x)]\nu_\alpha( d z)-f(x)\int_{\|z\|>\delta}
 [h(x+z)-h(x)]\nu_\alpha( d z).
 \label{eq:bilinear-centered-increments}
\end{align}

With the notation $F_\alpha g(x) =\pv\int[g(x)-g(x+z)]\nu_\alpha( d z)$, the first integral in \eqref{eq:bilinear-centered-increments} converges to $-F_\alpha f(x)$ and the second to $-F_\alpha h(x)$.  Denote the principal-value limit by $\mathcal J[f,h]:=\lim_{\delta\downarrow0}\mathcal J_\delta[f,h]$. Therefore, as $\delta\downarrow0$,
\begin{equation}
 -\nabla\cdot\mathcal J[f,h]
 =fF_\alpha h-hF_\alpha f.
 \label{eq:bilinear-current-divergence}
\end{equation}

Finally, \eqref{eq:score-current-proof-relation} implies $\nabla\cdot(fh\mathcal S_\alpha)=-\nabla\cdot\mathcal J$, which proves \eqref{eq:bilinear-fractional-identity}.

\subsection{Proof of Corollary~\ref{thm:stable-bridge-flow}}
\label{app:bridge-flow-proof}

Write $q_t=f_th_t/\mathcal Z$, where $\mathcal Z$ is independent of $t$ and $x$. Let $\mathcal L_t^*$ denote the density adjoint of the reference generator $\mathcal L_t$. Since $f_t$ and $h_t$ separately describe the density transition with the forward and backward timeline, they satisfy the forward and backward Kolmogorov equations, respectively. For instance,
\begin{equation}
 \partial_t f_t=\mathcal L_t^*f_t,
 \qquad (\partial_t+\mathcal L_t)h_t=0,
 \label{eq:two-kolmogorov-potentials}
\end{equation}

From \eqref{eq:two-kolmogorov-potentials},
\begin{equation}
 \partial_tq_t=\mathcal Z^{-1}
 \left(h_t\mathcal L_t^*f_t-f_t\mathcal L_t h_t\right).
 \label{eq:q-time-derivative-proof}
\end{equation}

For state-independent $a_t$, we expand the drift and Brownian parts of the right-hand side (RHS) of \eqref{eq:q-time-derivative-proof} as follows:
\begin{equation}
    h[-\nabla\cdot(bf)]-f(b\cdot\nabla h) =-\nabla\cdot(bfh),\label{eq:local-bilinear-continuity_1}
\end{equation}
\begin{equation}
    \frac12h\nabla\cdot(a\nabla f)-\frac12f\operatorname{tr}(a\nabla^2h) =-\nabla\cdot\left[\frac12afh(\nabla\log h-\nabla\log f)\right].
    \label{eq:local-bilinear-continuity_2}
\end{equation}

The stable jump part of \eqref{eq:q-time-derivative-proof} equals
\begin{align}
 \partial_tq_t\big|_{\rm jump}
 &=\frac{\gamma_t^\alpha}{\mathcal Z}
 \left(f_tF_\alpha h_t-h_tF_\alpha f_t\right)\nonumber\\
 &=\frac{\gamma_t^\alpha}{\mathcal Z}
 \nabla\cdot\left(f_th_t\mathcal S_\alpha[f_t,h_t]\right)\nonumber\\
 &=-\nabla\cdot\left[-\gamma_t^\alpha q_t
 \mathcal S_\alpha[f_t,h_t]\right],
 \label{eq:jump-bilinear-continuity}
\end{align}
where the second equality is due to Theorem~\ref{thm:bilinear-identity}. Combining \eqref{eq:local-bilinear-continuity_1}--\eqref{eq:jump-bilinear-continuity} verifies $\partial_tq_t+\nabla\cdot(q_tu_t)=0$ with $u_t$ in \eqref{eq:ordered-bridge-velocity}. Next, we demonstrate that the ODE can produce the objective distribution. Let $\Phi_{t\leftarrow s}$ be the flow generated by $u_t$, and define its pushforward measure by $\mu_t:=(\Phi_{t\leftarrow s})_\#q_s$. Obviously, we have $\Phi_{t\leftarrow s}(x)=z$ where $x\sim q_s$ and $z\sim \mu_t$. It represents that the initial point at $x$ is transferred to $z$ along the ODE defined by $u_t$. Thus, $\frac{ d}{ d t}\Phi_{t\leftarrow s}(x)=u_t(\Phi_{t\leftarrow s}(x))$. According to the chain rule, for every test function $\varphi\in C_c^\infty$,
\begin{align}\label{eq:pushforward}
\frac{ d}{ d t}\varphi(\Phi_{t\leftarrow s}(x))=&
\nabla\varphi(\Phi_{t\leftarrow s}(x))\cdot\frac{ d}{ d t}\Phi_{t\leftarrow s}(x)\nonumber\\
=&\nabla\varphi(\Phi_{t\leftarrow s}(x))\cdot u_t(\Phi_{t\leftarrow s}(x))
\end{align}

Integrating both sides of \eqref{eq:pushforward}, $(\Phi_{t\leftarrow s})_\#q_s$ solves the same weak continuity equation. In other words, we have
\begin{equation}
    \frac{ d}{ d t}\int\varphi d[(\Phi_{t\leftarrow s})_\#q_s]=\int\nabla\varphi\cdot u_t d[(\Phi_{t\leftarrow s})_\#q_s]
\end{equation}

Due to the uniqueness of the continuity equation, we must have $\mu_t=q_t$ and thus, $q_t=(\Phi_{t\leftarrow s})_\#q_s$. Then, the proof is completed.

\subsection{Proof of Proposition~\ref{prop:orientation}}
\label{app:orientation-proof}

Let the unnormalized segment integral be
\begin{equation}
 I[f,h](x)=\pv\int\!\int_0^1 z
 f(x-\vartheta z)h(x+(1-\vartheta)z)
  d\vartheta\nu_\alpha( d z).
\end{equation}

We set $u=-z$. Symmetry gives
$\nu_\alpha( d u)=\nu_\alpha( d z)$ and therefore
\begin{align}
 I[h,f](x)
 &=-\pv\int\!\int_0^1 u
 h(x+\vartheta u)f(x-(1-\vartheta)u)
  d\vartheta\nu_\alpha( d u).
\end{align}

Then, the variable transform $\zeta=1-\vartheta$ is applied. The product becomes $f(x-\zeta u)h(x+(1-\zeta)u)$ and then, $I[h,f]=-I[f,h]$.  Definition~\ref{def:ordered-score} is $\mathcal S_\alpha[f,h]=-I[f,h]/(f(x)h(x))$. Since the denominator is unchanged by swapping $f,h$, the stated antisymmetry follows.

\subsection{Proof of Theorem~\ref{theorem_1}}
\label{app:conditional-regression-proof}

The original optimization problem can be reformulated as follows:
\begin{align}\label{split_original_optimization_problem}
\mathbb{E}_{x\sim p(x)}[\Vert f^{\theta}(x)-l(x)\Vert^2]=\mathbb{E}_{x\sim p(x)}[\Vert f^{\theta}(x)\Vert^2]-2\mathbb{E}_{x\sim p(x)}[f^{\theta}(x)\cdot l(x)]+\mathbb{E}_{x\sim p(x)}[\Vert l(x)\Vert^2]
\end{align}

The third term in \eqref{split_original_optimization_problem} is independent of $\theta$ and can be omitted. For the second term,
\begin{align}\label{transform_original_to_condition}
\mathbb{E}_{x\sim p(x)}[f^{\theta}(x)\cdot l(x)]=&\int f^{\theta}(x)\cdot \int l(x|x_0)p(x_0|x)dx_0p(x)dx\nonumber\\
=&\int\int f^{\theta}(x)\cdot  l(x|x_0)p(x_0|x)p(x)dx_0dx\nonumber\\
=&\mathbb{E}_{x,x_0\sim p(x,x_0)}[f^{\theta}(x)\cdot l(x|x_0)]
\end{align}

Plugging \eqref{transform_original_to_condition} into \eqref{split_original_optimization_problem} completes the proof.

\subsection{Proof of Proposition~\ref{prop:bridge-target-moments}}
\label{app:moments-proof}
We first investigate the pointwise moment and then, extend the analysis to the time average case.
\paragraph{Moments with fixed times.}
For fixed $t\in(0,T)$ and endpoints $(x_0,y)$, the bridge density is
\begin{equation}
 q_t^{x_0,y}(x)
 =\frac{G_{\alpha,\tau_{0,t}}(x-m_{0,t}x_0)
         G_{\alpha,\tau_{t,T}}(y-m_{t,T}x)}
        {r_{0,T}(x_0,y)}.
 \label{eq:moment-proof-bridge-density}
\end{equation}
The denominator is positive and finite. The two scales and $m_{t,T}$ are strictly positive. Therefore, we obtain that
\begin{equation}
 f_t^{x_0}(x)\asymp\|x\|^{-d-\alpha},\qquad
 h_t^y(x)\asymp\|x\|^{-d-\alpha},\qquad
 q_t^{x_0,y}(x)\asymp\|x\|^{-2d-2\alpha},
 \label{eq:bridge-product-tail-proof}
\end{equation}
as $\|x\|\to\infty$. By \eqref{eq:fixed-dsm-target}, $\|D_t(x,x_0)\|\asymp\|x\|$ for sufficiently large $\|x\|$. Thus, for a sufficiently large radius $R_0$, the tail of its $p$th moment is comparable to
\begin{equation}
 \int_{R_0}^{\infty}r^p r^{-2d-2\alpha}r^{d-1}\,dr
 =\int_{R_0}^{\infty}r^{p-d-2\alpha-1}\,dr.
 \label{eq:moment-proof-radial-tail}
\end{equation}
This integral is finite exactly when $p<d+2\alpha$ and equality leads to logarithmic divergence. On bounded spatial sets, both the density and $D_t$ are bounded, which proves \eqref{eq:bridge-target-moment-condition}.

\paragraph{Averaging over the time interval.}
Here, we fix $(x_0,y)$. Continuity and strict positivity on the compact interval $I$ bound $m_{0,t},m_{t,T},\tau_{0,t}$ and $\tau_{t,T}$ away from zero. The stable scaling identity and the bounded endpoint shifts make the preceding density estimates uniform in $t\in I$. Consequently, there are finite constants $A_I,B_I$ such that
\begin{align}\label{eq:moment-proof-uniform-envelope_0}
    q_t^{x_0,y}(x)&\le A_I(1+\|x\|)^{-2d-2\alpha},
\end{align}
\begin{align}
 \|D_t(x,x_0)\|^p&\le B_I(1+\|x\|)^p,
 \label{eq:moment-proof-uniform-envelope}
\end{align}
where $x\in\R^d,t\in I$. For $p<d+2\alpha$, the product of these bounds is integrable over $\R^d$, so the $p$th moment is bounded uniformly on $I$. Integration against any probability measure $\lambda_I$ proves the finite direction of \eqref{eq:bridge-target-time-average}. If $p\ge d+2\alpha$, the spatial moment is infinite at every $t\in I$ by the first part, and the time average is therefore infinite as well. This proves the converse and completes the proof.

\subsection{Proof of Proposition~\ref{prop:correction-square-integrability}}
\label{app:correction-moments-proof}
Fix $(x_0,y)$ and abbreviate $f_t=f_t^{x_0}$, $h_t=h_t^y$. All constants below are independent of $t\in I$ and $x\in\R^d$.

\paragraph{Bounds for the transition densities.}
Define $w(x)=(1+\|x\|)^{-d-\alpha}$. The stable density bounds and the gradient estimate for the stable heat kernel~\cite{du2019gradient}, together with the bounds on the scales and location multipliers on $I$, give constants $a_0,A_0,A_1>0$ such that
\begin{align}
 a_0w(x)\le f_t(x)\le& A_0w(x),\nonumber\\
 a_0w(x)\le h_t(x)\le& A_0w(x),\nonumber\\
 \|\nabla f_t(x)\|+\|\nabla h_t(x)\|\le& A_1w(x).
 \label{eq:correction-proof-density-bounds}
\end{align}
Indeed, $f_t(x)=G_{\alpha,\tau_t}(x-m_tx_0)$ and $h_t(x)=G_{\alpha,\tau_{t,T}}(y-m_{t,T}x)$, and all scales and multipliers range over compact subsets of $(0,\infty)$. Their shifts are bounded because the endpoints are fixed. These observations give the uniform constants in  \eqref{eq:correction-proof-density-bounds}. Also, $\int_{\R^d}w(x)\,dx<\infty$ since $\alpha>0$.

For $0\le\vartheta\le1$, set
\begin{equation}
 F_t(x,z,\vartheta)=f_t(x-\vartheta z)h_t(x+(1-\vartheta)z),
\end{equation}
\begin{equation}
\mathcal J_t(x)=\pv\int_{\R^d}\!\int_0^1 zF_t(x,z,\vartheta)\,d\vartheta\nu_\alpha(dz).
\end{equation}
According to \eqref{eq:ordered-bridge-score},
$\mathcal S_\alpha[f_t,h_t](x)=-\mathcal J_t(x)/(f_t(x)h_t(x))$.
Then, our aim is to prove that $\mathcal J_t(x)$ is finite and in the following, we estimate the parts of $\mathcal J_t$ with $\|z\|\le1$ and $\|z\|>1$ separately.

\paragraph{Small jumps.}
For $\|z\|\le1$ and $|s|\le1$, the weights at all points $x+s z$ are bounded by $2^{d+\alpha}w(x)$. Applying the mean value theorem to $F_t$ and using \eqref{eq:correction-proof-density-bounds}, we know that there exists a constant $A_2$ such that
\begin{equation}
 |F_t(x,z,\vartheta)-F_t(x,-z,\vartheta)|
 \le A_2\|z\|w(x)^2.
 \label{eq:correction-proof-small-difference}
\end{equation}
Symmetry of $\nu_\alpha$ then bounds the small jump part by
\begin{align}
 &\left\|\frac12\int_{\|z\|\le1}\!\int_0^1
 z\big[F_t(x,z,\vartheta)-F_t(x,-z,\vartheta)\big]\,d\vartheta\nu_\alpha(dz)\right\|\nonumber\\
 &\hspace{2em}\le \frac{A_2}{2}w(x)^2\int_{\|z\|\le1}\|z\|^2\nu_\alpha(dz)
 \le A_3w(x)^2.
 \label{eq:correction-proof-small-current}
\end{align}
The last integral is finite because its radial factor is $\int_0^1s^{1-\alpha}\,ds=(2-\alpha)^{-1}$.

\paragraph{Large jumps.}
As for the case $\|z\|>1$, we first suppose that $r=\|x\|\ge2$. In the region $1<\|z\|<r/2$, both shifted arguments of $F_t$ have norm at least $r/2$. Hence, for constants $A_4,A_5$, we have
\begin{align}
 \int_{1<\|z\|<r/2}\!\int_0^1\|z\|F_t(x,z,\vartheta)\,d\vartheta\nu_\alpha(dz)
 &\le A_4w(x)^2\int_1^{r/2}s^{-\alpha}\,ds\nonumber\\
 &\le A_5(1+r)w(x)^2.
 \label{eq:correction-proof-intermediate-jumps}
\end{align}
For $\|z\|\ge r/2$, the identity $x=(1-\vartheta)(x-\vartheta z)+\vartheta(x+(1-\vartheta)z)$ implies that at least one shifted argument has norm at least $r$. Thus,
\begin{equation}
 F_t(x,z,\vartheta)\le A_0^2w(x)
 \big[w(x-\vartheta z)+w(x+(1-\vartheta)z)\big].
 \label{eq:correction-proof-product-bound}
\end{equation}
The two terms have the same integral after replacing $z$ by $-z$ and $\vartheta$ by $1-\vartheta$. In this case, it remains to bound
\begin{equation}
 B(x):=\int_0^1\!\int_{\|z\|\ge r/2}
 \|z\|^{1-d-\alpha}w(x-\vartheta z)\,dz\,d\vartheta.
 \label{eq:correction-proof-large-integral}
\end{equation}
Note that the integrand is nonnegative. Based on the change of variables $v=\vartheta z$, it can be deduced that
\begin{align}
 B(x)
 &=\int_{\R^d}\|v\|^{1-d-\alpha}w(x-v)
     \int_0^{\min\{1,2\|v\|/r\}}\vartheta^{\alpha-1}\,d\vartheta\,dv\nonumber\\
 &=\frac1\alpha\int_{\R^d}\|v\|^{1-d-\alpha}
     \min\left\{1,\left(\frac{2\|v\|}{r}\right)^\alpha\right\}w(x-v)\,dv.
 \label{eq:correction-proof-large-change-variables}
\end{align}
On $\|v\|\ge r/2$, the factor $\|v\|^{1-d-\alpha}$ is bounded by a constant times $r^{1-d-\alpha}$. On $\|v\|<r/2$, we have $w(x-v)\le2^{d+\alpha}w(x)$. Splitting \eqref{eq:correction-proof-large-change-variables} into these two regions yields
\begin{align}
 B(x)&\le A_6\left[
 r^{1-d-\alpha}\int_{\R^d}w(x-v)\,dv
 +r^{-\alpha}w(x)\int_{\|v\|<r/2}\|v\|^{1-d}\,dv\right]\nonumber\\
 &\le A_7\big[r^{1-d-\alpha}+r^{1-\alpha}w(x)\big]
 \le A_8(1+r)w(x),
 \label{eq:correction-proof-large-integral-bound}
\end{align}
where $A_6,A_7,A_8$ are some constants. In \eqref{eq:correction-proof-large-integral-bound}, the ball integral equals a finite constant times $r$ and the last inequality is due to $r\ge2$ and $\alpha>0$. Combining \eqref{eq:correction-proof-product-bound}--\eqref{eq:correction-proof-large-integral-bound} with $\nu_\alpha(dz)=c_{d,\alpha}\|z\|^{-d-\alpha}dz$, we have
\begin{equation}
 \int_{\|z\|\ge r/2}\!\int_0^1
 \|z\|F_t(x,z,\vartheta)\,d\vartheta\nu_\alpha(dz)
 \le A_9(1+r)w(x)^2.
 \label{eq:correction-proof-large-current}
\end{equation}

For $\|x\|\le2$, the integral over $1<\|z\|\le8$ is uniformly bounded. If $\|z\|>8$, at least one of $\vartheta$ and $1-\vartheta$ is at least $1/2$, so one shifted argument has norm at least $\|z\|/4$. \eqref{eq:correction-proof-density-bounds} then bounds $F_t$ by a constant times $\|z\|^{-d-\alpha}$. The remaining radial integral is bounded by a constant times $\int_8^\infty s^{-d-2\alpha}\,ds$, which is finite for every $d\ge1$ and $\alpha>0$. This proves a uniform bound for $\mathcal J_t(x)$.

Combining the small and large jump estimates and $f_t(x)h_t(x)\ge a_0^2w(x)^2$, we find that there exists a constant $A_{10}$ such that
\begin{equation}
 \|\mathcal S_\alpha[f_t,h_t](x)\|
 =\frac{\|\mathcal J_t(x)\|}{f_t(x)h_t(x)}
 \le A_{10}(1+\|x\|),
 \label{eq:correction-proof-score-growth}
\end{equation}
with $t\in I$. The analytic formula \eqref{eq:fixed-dsm-target} also gives $\|D_t(x,x_0)\|\le A_{11}(1+\|x\|)$ on $I$. Since $C_t=\mathcal S_\alpha[f_t,h_t]-D_t$, the triangle inequality proves \eqref{eq:correction-linear-growth}. Note that we herein aim at the finiteness of the correction term and thus, we only focus on the existence of all constants $A_j,j=1,\cdots,11$ instead of determining their values.

\paragraph{Second moments and the truncated target.}
The bridge density bound in \eqref{eq:moment-proof-uniform-envelope_0} and \eqref{eq:correction-linear-growth} give a constant $A_{12}$ such that
\begin{equation}
 \sup_{t\in I}\E_{q_t^{x_0,y}}\|C_t(X_t;x_0,y)\|^2
 \le A_{12}\int_{\R^d}(1+\|x\|)^{2-2d-2\alpha}\,dx<\infty
 \label{eq:correction-proof-second-moment}
\end{equation}
when $d+2\alpha>2$. Integrating this uniform bound against $\lambda_I$ proves \eqref{eq:correction-time-second-moment}. Finally, for $\|z\|\le1$, \eqref{eq:correction-proof-density-bounds} and the mean value theorem give a constant $A_{13}$ such that
\begin{equation}
 \frac{f_t(x-\vartheta z)}{f_t(x)}
 \left|\frac{h_t(x+(1-\vartheta)z)}{h_t(x)}-1\right|
 \le A_{13}\|z\|.
 \label{eq:correction-proof-local-ratio}
\end{equation}
Therefore, for $0<\delta\le1$, the part removed from \eqref{eq:bridge-correction} satisfies
\begin{equation}
 \sup_{t\in I,\,x\in\R^d}
 \|C_t(x;x_0,y)-C_{t,\delta}(x;x_0,y)\|
 \le A_{13}\int_{\|z\|\le\delta}\|z\|^2\nu_\alpha(dz)
 \le A_{14}\delta^{2-\alpha}.
 \label{eq:correction-proof-truncation-bound}
\end{equation}
Using $\|C_{t,\delta}\|^2\le2\|C_t\|^2+2A_{14}^2\delta^{4-2\alpha}$ and \eqref{eq:correction-proof-second-moment}, the square integrability of the truncated target is proved.

\subsection{Derivation of the low-dimensional correction evaluation}
\label{app:correction-reduction-proof}
All integrals are first restricted to the annulus $\delta<\|z\|<R$. The principal-value limit is taken only after these identities have been established.

\paragraph{Dependence on two residual vectors.}
Fix $(t,x,x_0,y)$ and use the residuals $a,b$ from \eqref{eq:correction-residual-subspace}. The two ratios in \eqref{eq:bridge-correction} exactly equal
\begin{align}
 \frac{f_t^{x_0}(x-\vartheta z)}{f_t^{x_0}(x)}
 &=\frac{g_{d,\alpha,\tau_t}(\|a-\vartheta z\|)}
         {g_{d,\alpha,\tau_t}(\|a\|)},\nonumber\\
 \frac{h_t^y(x+(1-\vartheta)z)}{h_t^y(x)}
 &=\frac{g_{d,\alpha,\tau_{t,T}}
       (\|b-m_{t,T}(1-\vartheta)z\|)}
         {g_{d,\alpha,\tau_{t,T}}(\|b\|)}.
 \label{eq:correction-proof-radial-ratios}
\end{align}

Let $Q$ be any orthogonal $d\times d$ matrix that fixes both $a$ and $b$. Then, $\|Qz\|=\|z\|$ and the scalar ratios in \eqref{eq:correction-proof-radial-ratios} are unchanged under $z\mapsto Qz$. The annulus and isotropic L\'{e}vy measure are also unchanged. A change of variables in the correction integral gives $Q C_{t,\delta,R}=C_{t,\delta,R}$. In particular, reflection of the orthogonal complement $E^\perp$ changes the sign of its vector component and fixes the component in $E$. Hence $C_{t,\delta,R}\in E$, and the same holds for its limit. If $a=b=0$, all orthogonal matrices are allowed, so the only possible vector is $C_{t,\delta,R}=0$ and $C_t=0$.

\paragraph{Integration over the orthogonal complement.}
For $k>0$ and $\ell=d-k>0$, choose a $d\times\ell$ matrix $V$ completing $U$ to an orthogonal basis, so that $U^\top V=0$ and $V^\top V$ is the $\ell\times\ell$ identity matrix. In this case, every jump admits the unique decomposition as follows:
\begin{equation}
 z=Uu+Vv,
 \label{eq:correction-proof-jump-coordinates}
\end{equation}
where $dz=du\,dv$, $u\in\R^k$ and $v\in\R^\ell$. Since $a=UA$ and $b=UB$, orthogonality indicates
\begin{align}
 \|a-\vartheta z\|^2
 &=\|A-\vartheta u\|^2+\vartheta^2\|v\|^2,\nonumber\\
 \|b-m_{t,T}(1-\vartheta)z\|^2
 &=\|B-m_{t,T}(1-\vartheta)u\|^2
   +m_{t,T}^2(1-\vartheta)^2\|v\|^2,\nonumber\\
 \|z\|^2&=\|u\|^2+\|v\|^2.
 \label{eq:correction-proof-norm-identities}
\end{align}
Hence, the scalar integrand depends on $v$ only through $\rho=\|v\|$. Set $v=\rho\omega$ with $\omega$ on the unit sphere in $\R^\ell$ and let $d\sigma(\omega)$ be its surface measure. With the aid of the polar-coordinate formula and symmetry, we have
\begin{equation}
 dv=\rho^{\ell-1}d\rho\,d\sigma(\omega),\qquad
 \int d\sigma(\omega)=\omega_{\ell-1},\qquad
 \int\omega\,d\sigma(\omega)=0.
 \label{eq:correction-proof-angular-average}
\end{equation}
For $\ell=1$, the unit sphere is the two-point set $\{-1,1\}$. Its surface measure is counting measure, assigning mass one to each point. Thus, $\omega_0=1+1=2$ and $\int\omega\,d\sigma(\omega)=(-1)+1=0$. The polar-coordinate formula becomes $\int_{\R}\varphi(v)\,dv=\int_0^\infty[\varphi(\rho)+\varphi(-\rho)]\,d\rho$ for every integrable function $\varphi:\R\to\R$, so \eqref{eq:correction-proof-angular-average} remains valid. Averaging the vector $z=Uu+\rho V\omega$ removes its orthogonal component exactly and yields
\begin{align}
 C_{t,\delta,R}
 =-c_{d,\alpha}\omega_{\ell-1}U
 \int_0^1\!\int_{\mathcal A_{\delta,R}}
 \frac{u\,\mathfrak B_t(u,\rho,\vartheta)}
 {(\|u\|^2+\rho^2)^{(d+\alpha)/2}}
 \rho^{\ell-1}\,du\,d\rho\,d\vartheta.
 \label{eq:correction-proof-before-antithetic}
\end{align}
The domain is symmetric in $u$ and $\mathfrak B_t$ is exactly \eqref{eq:correction-reduced-ratio}. Replacing $u$ by $-u$ in \eqref{eq:correction-proof-before-antithetic} and averaging the two expressions proves \eqref{eq:correction-reduced-integral}, including its minus sign and factor $1/2$. If $\ell=0$, the jump is $z=Uu$ and the orthogonal variable vanishes, which completes the proof of Proposition~\ref{prop:correction-dimension-reduction}.

\subsection{Proof of Proposition~\ref{prop:noncommutation}}
\label{app:nonlocal-proof}

Assume that the representation \eqref{eq:noncommutation} holds for every $\phi\in C_c^2(\R^d)$.  Since $h$ is nonconstant and the stable measure has full directional support, choose $x$ and a displacement $z_0\neq0$ such that $h(x+z_0)\neq h(x)$. Continuity of $h$ gives a sufficiently small radius $r>0$ such that $\frac{h(x+z)}{h(x)}-1$ admits the same sign for $z\in B(z_0,r)$.  Then, we decrease $r$ further until the closed ball $\bar B(x+z_0,r)$ does not contain $x$.

Next, we choose a nonnegative and nonzero function $\phi\in C_c^\infty(\R^d)$ with the support $\operatorname{supp}\phi\subset B(x+z_0,r)$. The function $\phi$ is defined and smooth on all of $\R^d$. Here, ``supported in the ball'' represents that it is identically zero outside the closed set on which it may be nonzero. Because $x\notin\operatorname{supp}\phi$ and the support is closed, there is an open neighborhood set of $x$ in which $\phi\equiv0$. Therefore,
\begin{equation}
 \phi(x)=0,\qquad \nabla\phi(x)=0,\qquad
 \nabla^2\phi(x)=0.
 \label{eq:bump-local-jet-zero}
\end{equation}

In this way, the entire local Taylor information vanishes there. Then, we focus on the conditioned and reference jump operators at this $x$.  By \eqref{eq:bump-local-jet-zero}, both the value term and the compensation term vanish, and any proposed local correction $c_h(x)\cdot\nabla\phi(x)$ also equals zero. The difference between the two jump operators reduces to
\begin{equation}
 \int_{B(z_0,r)}\phi(x+z)
 \left[\frac{h(x+z)}{h(x)}-1\right]\nu( d z).
 \label{eq:nonlocal-bump-contradiction}
\end{equation}

On the other hand, the integrand in \eqref{eq:nonlocal-bump-contradiction} has a fixed nonzero sign wherever $\phi(x+z)>0$, and a stable measure assigns positive mass to every nonempty open ball away from the origin. Consequently, the integral is nonzero, which contradicts the proposed local representation, whose correction is zero by \eqref{eq:bump-local-jet-zero}.

The same argument shows that equality for all compactly supported test functions would require $h(x+z)=h(x)$ for almost every $z$ and $x$.  Irreducibility of the stable kernel then forces $h$ to be constant. Therefore, the nonconstant endpoint potential changes the nonlocal jump operator and cannot be compressed into a drift depending only on local derivatives of $h$. Then, we can conclude this proof.

\subsection{Proof of Theorem~\ref{thm:small-jump-limit}}
\label{app:small-jump-proof}

Recall that for the symmetric reference kernel, $k_\varepsilon^h(u,z)=k_\varepsilon(z)h(u+z)/h(u)$. At segment coordinate $\vartheta$, the jump starts at $u=x-\vartheta z$ and ends at $u+z=x+(1-\vartheta)z$. Thus,
\begin{equation}
 B_\vartheta(x,z)=q(x-\vartheta z)
 \frac{h(x+(1-\vartheta)z)}{h(x-\vartheta z)}.
 \label{eq:small-jump-B-definition}
\end{equation}

We now derive the required intermediate expansion explicitly. Let $g=\log h$, which is $C^3$ on the region as $h$ is positive. With the aid of Taylor's theorem, for $\vartheta\in[0,1]$,
\begin{equation}
    q(x-\vartheta z) =q(x)-\vartheta\nabla q(x)\cdot z+O(\|z\|^2),
\end{equation}
\begin{equation}
    g(x+(1-\vartheta)z) =g(x)+(1-\vartheta)\nabla g(x)\cdot z +\frac12(1-\vartheta)^2z^\top\nabla^2g(x)z +O(\|z\|^3),
\end{equation}
\begin{equation}
    g(x-\vartheta z) =g(x)-\vartheta\nabla g(x)\cdot z +\frac12\vartheta^2z^\top\nabla^2g(x)z +O(\|z\|^3).
\end{equation}

With manipulations, we have
\begin{align}
 g(x+(1-\vartheta)z)-g(x-\vartheta z)
 &=\nabla g(x)\cdot z
 +\frac12(1-2\vartheta)z^\top\nabla^2g(x)z
 +O(\|z\|^3)\nonumber\\
 &=\nabla\log h(x)\cdot z+O(\|z\|^2).
 \label{eq:small-jump-log-ratio-expansion}
\end{align}

The full jump displacement is $z$ regardless of where $x$ lies on the segment. Since the exponent in \eqref{eq:small-jump-log-ratio-expansion} is $O(\|z\|)$, the scalar expansion $e^r=1+r+O(r^2)$ yields
\begin{equation}
 \frac{h(x+(1-\vartheta)z)}{h(x-\vartheta z)}
 =1+\nabla\log h(x)\cdot z+O(\|z\|^2).
 \label{eq:small-jump-ratio-expansion}
\end{equation}

Combining the above equations, we have
\begin{equation}
 B_\vartheta(x,z)=q(x)
 +\big[q(x)\nabla\log h(x)-\vartheta\nabla q(x)\big]\cdot z
 +O(\|z\|^2).
 \label{eq:small-jump-B-expansion}
\end{equation}

Note that the product of two first-order terms is $O(\|z\|^2)$. We insert \eqref{eq:small-jump-B-expansion} into the segment current and then,
\begin{align}
 J_{q,k_\varepsilon^h}(x)
 &=\int\int_0^1 zB_\vartheta(x,z) d\vartheta k_\varepsilon(z) d z\nonumber\\
 &=q\int zk_\varepsilon(z) d z+\left(\int zz^\top k_\varepsilon(z) d z\right)
 \left[q\nabla\log h-\left(\int_0^1\vartheta d\vartheta\right)\nabla q\right]
 +\mathrm{Rem}_\varepsilon,
 \label{eq:small-jump-current-expansion}
\end{align}
where we use the matrix identity
$z(v\cdot z)=zz^\top v$. The zeroth-order term is cancelled due to the symmetry and we have $\int zk_\varepsilon(z) d z=0$. Because $k_\varepsilon$ is supported in a shrinking neighborhood, the Taylor remainder is uniform on its support. Since the remainder in $B_\vartheta$ is multiplied by the outer $z$ in the current, combined with the assumption, we have
\begin{equation}
 \|\mathrm{Rem}_\varepsilon\|
 \leq C\int\|z\|^3k_\varepsilon(z) d z=o(1)
 \label{eq:small-jump-remainder-bound}
\end{equation}

Finally, it can be obtained that
\begin{equation}
 J_{q,k_\varepsilon^h}
 =A_\varepsilon\left(q\nabla\log h-\frac12\nabla q\right)+o(1).
 \label{eq:small-jump-current-limit-proof}
\end{equation}

The proof is completed by dividing \eqref{eq:small-jump-current-limit-proof} by $q(x)>0$ and setting $A_\varepsilon\to A$.

\subsection{Proof of Theorem~\ref{thm:end-to-end}}
\label{app:end-to-end-proof}
First, we couple $X_H\sim\bar q_H^y$ and $\hat X_H\sim\hat q_H^y$ optimally in $W_2$, i.e.,
\begin{equation}
    W_2(\bar q_H^y,\hat q_H^y)=\left[\inf_{\pi\in\Pi(\bar q_H^y,\hat q_H^y)}\int\Vert x-\bar{x}\Vert^2\pi(dx,d\bar{x})\right]^{\frac{1}{2}}
\end{equation}
where $\Pi(\mu,\nu)$ is the set of couplings of probability measures $\mu,\nu$ and $\|Z\|_{L^2}:=(\E\|Z\|^2)^{1/2}$. Evolve both variables backward on the time interval $I$: $X$ follows the exact velocity $u$, whereas $\hat X$ follows the exact flow of the learned velocity $\hat u$.  Define
\begin{equation}
 E_t:=X_t-\hat X_t,\qquad
 e_u(t):=\|u_t(\hat X_t,y)-\hat u_t(\hat X_t,y)\|_{L^2}.
 \label{eq:learned-flow-pointwise-error}
\end{equation}

For $\varepsilon_0\leq t\leq H$, based on the Lipschitz property of $u_t$ and Minkowski's inequality,
\begin{equation}
 \|E_t\|_{L^2}
 \leq\|E_H\|_{L^2}
 +\int_t^H L_r\|E_r\|_{L^2} d r
 +\int_t^H e_u(r) d r.
 \label{eq:backward-gronwall-start}
\end{equation}

According to the Gr\"onwall inequality, we have
\begin{align}
 \|E_{\varepsilon_0}\|_{L^2}
 &\leq G_I\|E_H\|_{L^2}
 +\int_{\varepsilon_0}^H G_I(t)e_u(t) d t,
 \label{eq:backward-gronwall-result}
\end{align}
where
\begin{align}
 G_I:=\exp\left(\int_{\varepsilon_0}^H L_r d r\right),
 \qquad
 G_I(t):=\exp\left(\int_{\varepsilon_0}^t L_r d r\right)
 \leq G_I.
 \label{eq:bridge-flow-stability-factor}
\end{align}

Based on optimality of the boundary coupling and definitions of $\varepsilon_{\rm init}$ and $\varepsilon_{\rm model}$,
\begin{equation}
 \|E_H\|_{L^2}=\varepsilon_{\rm init},
 \qquad
 \int_{\varepsilon_0}^He_u(t) d t=\varepsilon_{\rm model}.
\end{equation}

Consequently,
\begin{equation}
 \|E_{\varepsilon_0}\|_{L^2}
 \leq G_I
 \big(\varepsilon_{\rm init}+\varepsilon_{\rm model}\big).
 \label{eq:compact-continuous-flow-error}
\end{equation}

Since the law of $(X_{\varepsilon_0},\hat X_{\varepsilon_0})$ is a candidate transport coupling, we have $W_2(\bar q_{\varepsilon_0}^y,\Law(\hat X_{\varepsilon_0}))\leq\|E_{\varepsilon_0}\|_{L^2}$.  If
$\hat X_{\varepsilon_0}^{K}$ is the output of the $K$-step numerical solver, the assumed $p$-th order estimate and the triangle inequality lead to
\begin{equation}
 W_2(\bar q_{\varepsilon_0}^y,\Law(\hat X_{\varepsilon_0}^{K}))
 \leq G_I
 (\varepsilon_{\rm init}+\varepsilon_{\rm model})
 +C_{\rm ode}K^{-p}.
 \label{eq:compact-solver-error-proof}
\end{equation}

Absorbing $G_I$ and $C_{\rm ode}$ into $C_I$, \eqref{eq:simple-sampling-rate} can be obtained. If we further do not consider the additional sampling error, i.e., $\varepsilon_{\rm init}=\varepsilon_{\rm model}=0$, we obtain the simplified result $W_2(\bar q_{\varepsilon_0}^y,\Law(\hat X_{\varepsilon_0}^{K}))\leq C_{\rm ode}K^{-p}$. It is consistent with existing results in the LIM models. Moreover, it is remarked that we herein only derive a general error bound for the proposed sampler without introducing many assumptions. To obtain a tighter and more elaborated bound, more restrictions are needed. It can be considered as a future direction and is out of the scope of this paper.

\section{Future directions}\label{app:future direction}
Based on this paper, there are still several important directions worth studying in the future. We summarize them as follows:
\begin{enumerate}
\item{\textit{Schrödinger bridge models:} This paper assumes that the paired dataset is obtainable. In other words, for every given original data point $x_0$ at the time index $t=0$, the corresponding endpoint $y$ has been determined and is attainable for training and sampling. There are also scenarios in which the paired dataset cannot be obtained for various reasons. In addition, the paired dataset can be rather limited in extreme scenarios and complex tasks. In this case, we need to focus on the general Schrödinger bridge models, which establish the optimization problem where the endpoint coupling $\pi(dx_0,dy)$ is also to be determined. However, different from the Brownian motion settings, many existing optimization algorithms and results become invalid. For example, if we utilize KL divergence as the loss objective, it cannot be transformed into the quadratic loss function, and there is no closed-form expression in general. This can introduce significant challenges in algorithm design and tremendous time consumption during optimization since the numerical integral might be needed.}
\item{\textit{General endpoint constraints:} In this paper, we mainly focus on the hard endpoint constraint. Under this assumption, for every $x_0$, $y$ has been fixed by the dataset. When we modify the hard constraint into the soft constraint, the endpoint can also be other points except for $y$ but suffers larger loss. Thus, we may expect that the learned velocity is further averaged since for every single $x_0$, there are infinitely many path samples due to the soft constraint. The concrete influence on the sampling approach and generation performance remains an interesting question.}
\item{\textit{Stochastic sampler:} We propose the deterministic ODE sampler to recover the original $x_0$ given $y$. For models driven by Brownian motions, the translation between ODE and SDE is straightforward at both the density evolution equation and sampling algorithm levels. However, for bridge models under a L\'{e}vy process, the stochastic sampling is rather challenging as the backward dynamics of a L\'{e}vy process cannot be written as another L\'{e}vy process. In this case, the marginal density ratio which is nonlocal information is required to generate jump samples. However, it is quite difficult for networks to learn the whole high-dimensional data distributions. For the ODE framework, this challenge is transformed into the learned velocity, which is also nonlocal.}
\end{enumerate}

\section{Additional experimental results}\label{app:additional experimental results}

This appendix collects the experimental details and qualitative results corresponding to the quantitative comparisons in Section~\ref{sec:experiments}.

\subsection{Experimental setups and network configurations}
\label{app:experimental-setups}

The lower time cutoff is denoted by $\varepsilon_0>0$ and the upper cutoff by $\ebd>0$. Constant reference coefficients are written as $\beta(t)\equiv\beta$ and $\gamma(t)\equiv\gamma$. Moreover, the network channels of the proposed method are for $D_t$ and $C_t$. Thus, the overall parameter number of the Levy bridge model should be twice that of the network with corresponding configurations. We increase channels of the baseline networks to approximately match the total parameter number of networks used by the L\'{e}vy bridge model. For example, for tasks on $64\times64$ images, the U-Net channels of our model and baselines are $[24,48,88,184]$ and $[32,64,128,256]$ and their parameter numbers equal $2.9\text{ M}\times2=5.8 \text{ M}$ and 5.7 M, respectively.

\subsubsection{CIFAR-10 denoising}
\label{app:cifar-setup}

CIFAR-10 contains $32\times32$ red--green--blue (RGB) images, with disjoint training and test sets~\cite{krizhevsky2009cifar}. Clean images are mapped to $[-1,1]$ and paired with observations $Y=X_0+\sigma\epsilon$, where $\epsilon$ is a vector of independent standard Gaussian entries and $\sigma$ is measured in these normalized coordinates. Note that the observation noise is Gaussian even when the bridge reference is stable. Training pairs use fresh observation noise, whereas test corruptions are fixed by image index and seed, ensuring that competing methods receive exactly the same noisy observations. The values $\sigma\in\{0.36,0.6,1\}$ in Table~\ref{tab:experiment 2} define separate denoising settings.

Table~\ref{tab:cifar-settings} records the configurations of baselines and the Levy bridge model for denoising tasks. All image networks receive the noisy observation as conditioning information. The DDPM baseline uses a variance-preserving (VP) rate increasing from $0.1$ to $20$, FM regresses the velocity of a linear Gaussian interpolation, and LIM uses stable index $1.8$ and a cosine stable schedule with offset $0.008$. Besides, LIM applies the smooth L1 regression as suggested in \cite{yoon2023levy}. DDBM sets the bridge noise scale $1$. GOUB and UniDB use OU rate and scale $1$, with inverse terminal penalty $0.05$ for UniDB and an L1 Gaussian-noise objective in the image implementation. Their networks retain the same noisy-image conditioning as the proposed method.

\begin{table}[H]
\color{black}
\hypersetup{citecolor=black,linkcolor=black,urlcolor=black}
\captionsetup{font={small,color=black},labelfont={color=black}}
\centering
\caption{CIFAR-10 implementation settings.}
\label{tab:cifar-settings}
\begin{tabular}{>{\raggedright\arraybackslash}p{0.28\linewidth}>{\raggedright\arraybackslash}p{0.33\linewidth}>{\raggedright\arraybackslash}p{0.33\linewidth}}
\toprule
Setting & Proposed & Baselines\\
\midrule
Input resolution & $32\times32\times3$ & Same\\
Backbone widths & $[32,64,128]$ & $[48,88,184]$\\
Dropout & $0.1$ & $0$\\
Training times & Uniform on $[0.005,0.995]$ & Uniform on $[0.001,0.999]$ \\
ODE grid & Cosine-spaced physical times & Same\\
Reference parameters & $(\alpha,\beta,\gamma,T)=(1.8,0,0.8,1)$ & As described in the text\\
Time cutoffs & $\varepsilon_0=\ebd=0.005$ & $10^{-3}$\\
Batch size / epochs & $32$ / $15$ & Same\\
Optimizer / learning rate & AdamW / $10^{-4}$ & Same\\
EMA / gradient clipping & $0.999$ / norm $1$ & Same\\
ODE steps & $100$ & Same\\
\bottomrule
\end{tabular}
\end{table}

For paired evaluation, restored and clean images are mapped to $[0,1]$. Peak signal-to-noise ratio (PSNR) is averaged per image with unit peak intensity; the structural similarity index (SSIM) measures structural similarity~\cite{wang2004ssim}, and learned perceptual image patch similarity (LPIPS) uses the AlexNet perceptual features~\cite{zhang2018lpips}. Higher PSNR and SSIM and lower LPIPS indicate better paired fidelity.

\subsubsection{CelebA-64 and AFHQ-64 inpainting}
\label{app:inpainting-setup}

Finally, inpainting tasks are chosen on different datasets. CelebA~\cite{liu2015celeba} and AFHQ~\cite{choi2020stargan} provide human and animal face images, respectively. Both datasets are evaluated at $64\times64$ RGB resolution using separate training and evaluation splits. Let $M\in\{0,1\}^{64\times64}$ indicate missing pixels, with $M=1$ in the hole and the same mask broadcast over RGB channels. In normalized $[-1,1]$ coordinates, the observation is
\begin{equation}
 Y=(1-M)\odot X_0+M\odot\mathbf 1,
 \label{eq:experiment-inpainting-observation}
\end{equation}
where $\odot$ denotes elementwise multiplication and $\mathbf1$ is the white fill image. We consider randomly positioned masks formed by multiple narrow line segments. Test masks are fixed by image index and seed and are shared across methods. Full-image PSNR, SSIM and LPIPS follow the denoising tasks. Missing-region mean squared error (MSE) and PSNR are examined separately, with the squared error normalized by the number of missing RGB entries. This is necessary because full-image scores can improve through the visible region even when mask completion deteriorates. Table~\ref{tab:inpainting-settings} provides the CelebA-64 configuration. For each dataset, we average per-image scores over 256 fixed held-out images and then over five sampling runs. The AFHQ-64 subset is fixed by stratified random selection from the official validation split, with $86$ cat, $85$ dog and $85$ wild-animal images. Within each run, all methods share the same images and masks.

\begin{table}[H]
\color{black}
\hypersetup{citecolor=black,linkcolor=black,urlcolor=black}
\captionsetup{font={small,color=black},labelfont={color=black}}

\centering
\caption{Configuration of inpainting tasks based on CelebA-64 and AFHQ-64 datasets.}
\label{tab:inpainting-settings}
\begin{tabular}{>{\raggedright\arraybackslash}p{0.40\linewidth}>{\raggedright\arraybackslash}p{0.54\linewidth}}
\toprule
Terms & Configurations\\
\midrule
Conditioning & Corrupted image and binary mask\\
Reference $(\alpha,\beta,\gamma,T)$ & $(1.8,0,1.5,1)$\\
Cutoffs $(\varepsilon_0,\ebd)$ & $(0.01,0.01)$\\
U-Net widths & $[24,48,88,184]$ for our method and $[32,64,128,256]$ for baselines\\
Residual blocks / dropout & Two per level / $0.1$\\
Mask / visible pixel weights & $1$ / $1$\\
Stroke count & Uniform integer from $36$ to $45$\\
Stroke length / width & $15$--$18$ pixels / $2$--$3$ pixels\\
Stroke placement / fill & Random positions and orientation / white value $1$\\
Training / test masks & Vary by epoch / fixed by image index and seed\\
Batch size & $8$\\
Optimizer / learning rate & AdamW / $2\times10^{-4}$\\
EMA / gradient clipping & $0.999$ / norm $1$\\
C quadrature & $64\times64$ settings in Table~\ref{tab:quadrature-settings}\\
ODE steps & $100$\\
\bottomrule
\end{tabular}
\end{table}

\subsection{Configurations for evaluation of the correction term}
\label{app:correction-evaluation}

\paragraph{Numerical evaluation of the correction.}
Proposition~\ref{prop:correction-dimension-reduction} removes the high-dimensional angular integration analytically. In the implementation, the residual plane is parameterized by jump radius $r$, segment position $\vartheta$, projected angular radius and in-plane phase. The image rule uses $16$, $12$, $12$ and $32$ nodes in these four variables, respectively, giving $73{,}728$ scalar quadrature points per paired state. The jump radius is restricted to $[10^{-2},10]$. Table~\ref{tab:quadrature-settings} summarizes the construction. Note that the transition density is tabulated once at unit scale and reused through \eqref{eq:correction-radial-profile}. Only the norms and inner products of the two residuals are needed to form their basis. No full $d\times d$ rotation is constructed. Thus, increasing from CIFAR-10 to $64\times64$ images increases vector size linearly instead of adding quadrature variables or Cartesian grid directions.

\begin{table}[H]
\color{black}
\hypersetup{citecolor=black,linkcolor=black,urlcolor=black}
\captionsetup{font={small,color=black},labelfont={color=black}}
\centering
\caption{Numerical settings for evaluation of the correction term.}
\label{tab:quadrature-settings}
\begin{tabular}{>{\raggedright\arraybackslash}p{0.36\linewidth}>{\raggedright\arraybackslash}p{0.18\linewidth}>{\raggedright\arraybackslash}p{0.19\linewidth}>{\raggedright\arraybackslash}p{0.19\linewidth}}
\toprule
Quantity  & CIFAR-10 & $64\times64$ RGB\\
\midrule
Image size / dimension $d$  & $32\times32$ / $3072$ & $64\times64$ / $12288$\\
Correction integration variables  & $4$ & $4$\\
Radius / segment nodes  & $16$ / $12$ & $16$ / $12$\\
Projected-radius / phase nodes  & $12$ / $32$ & $12$ / $32$\\
Total nodes  & $73{,}728$ & $73{,}728$\\
\bottomrule
\end{tabular}
\end{table}

\subsection{Qualitative comparison results}
\label{app:qualitative-results}

\subsubsection{CIFAR-10 denoising}
\label{app:cifar-qualitative}

Here, we apply the image denoising task to examine whether the Levy bridge model can recover the images from the noisy version. We consider different noise scaling parameters, e.g., $\sigma\in\{0.36,0.6,1\}$ where figure pixels are normalized. Actually, when $\sigma=1$, the clean image content is difficult to discern, in which case the denoising is rather difficult. We still provide both qualitative and quantitative comparisons. The corresponding quantitative results are reported in Table~\ref{tab:experiment 2}. Here, we consider three metrics: PSNR, SSIM and LPIPS.

\begin{figure}[htbp]
\centering
\includegraphics[width=6in]{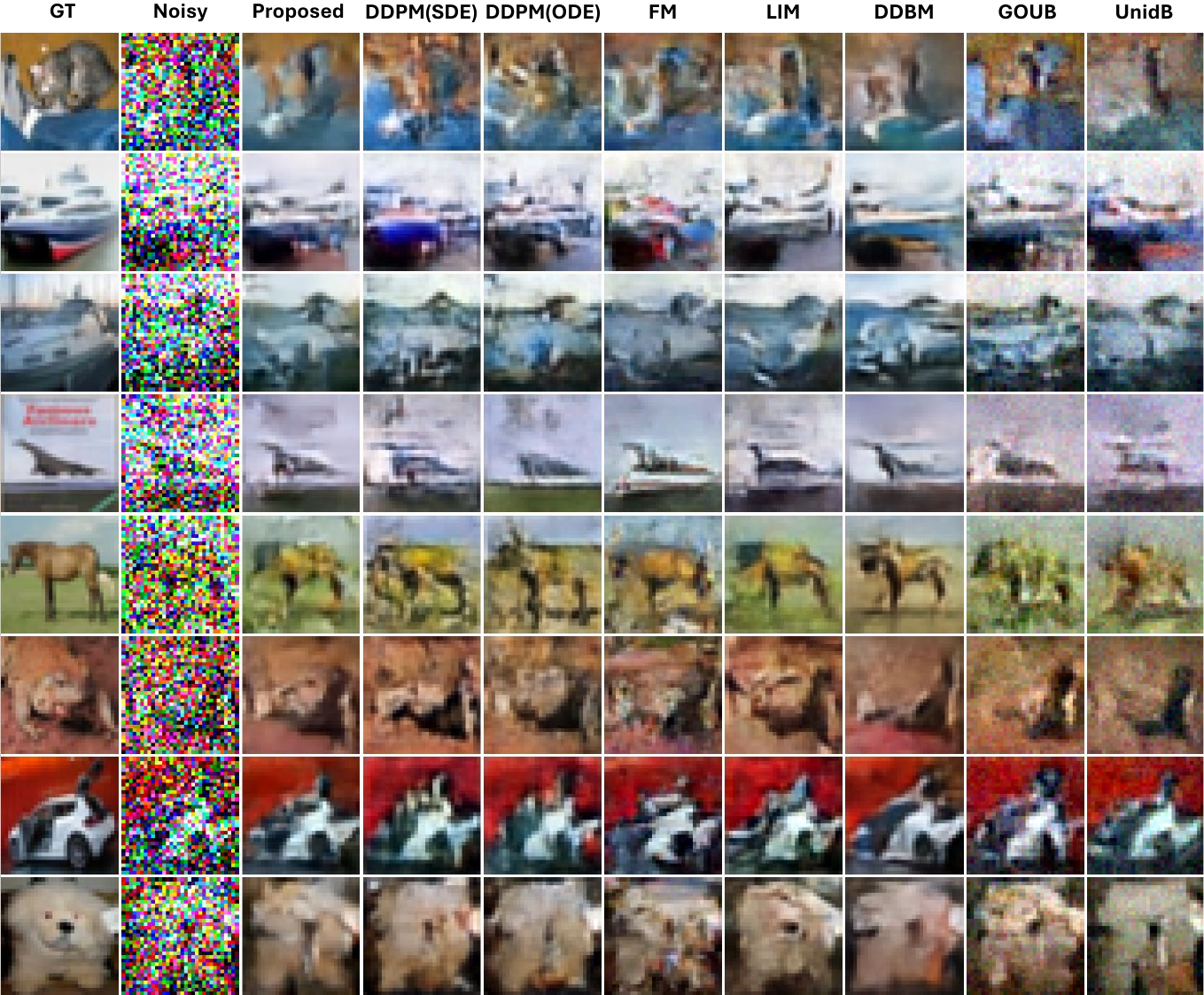}
\caption{Qualitative comparisons of image denoising based on CIFAR-10 with the noise scaling parameter $\sigma=1$.}
\label{fig:CIFAR_experiment_1}
\end{figure}

\begin{figure}[htbp]
\centering
\includegraphics[width=6in]{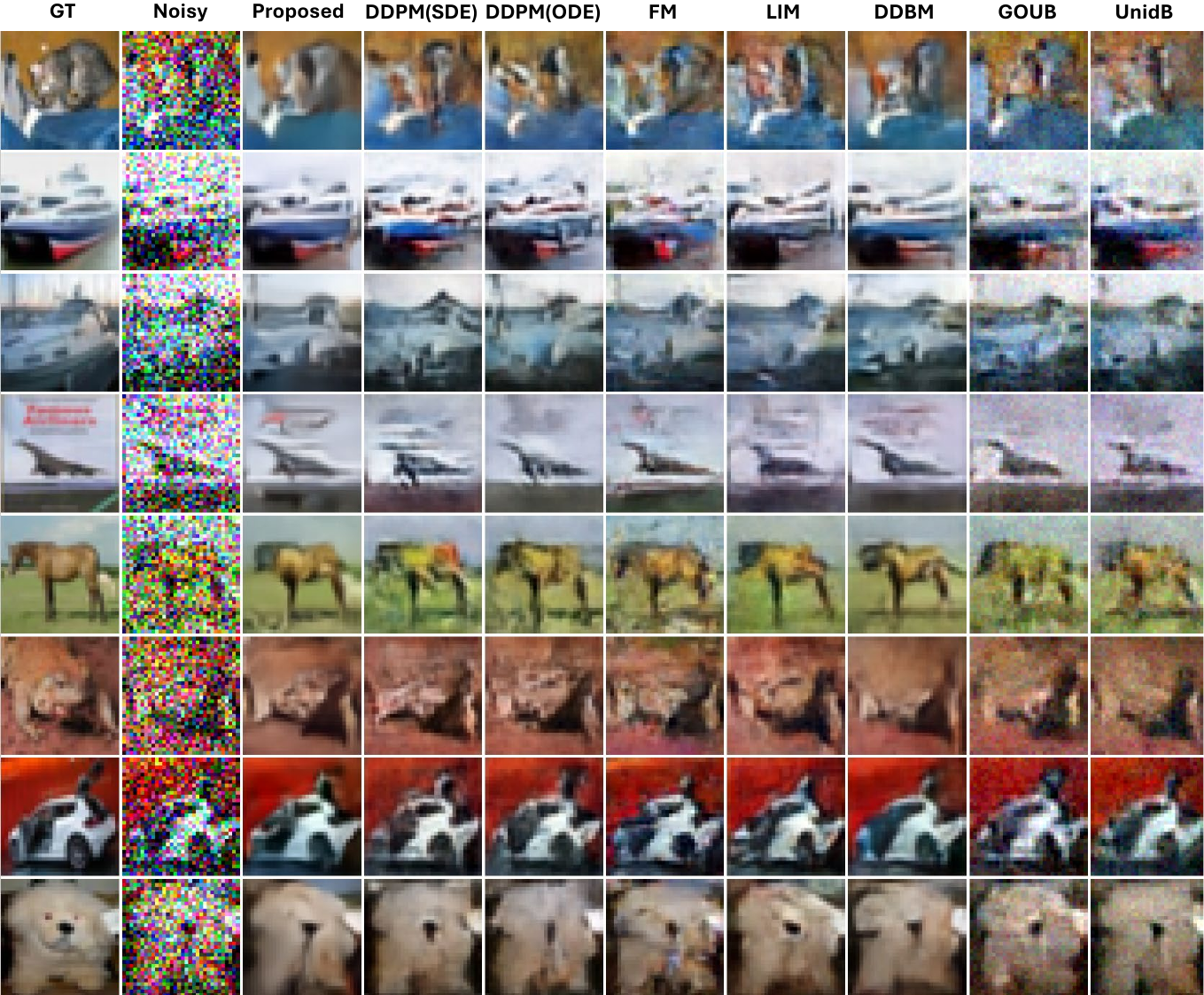}
\caption{Qualitative comparisons of image denoising based on CIFAR-10 with the noise scaling parameter $\sigma=0.6$.}
\label{fig:CIFAR_experiment_2}
\end{figure}

\begin{figure}[htbp]
\centering
\includegraphics[width=6in]{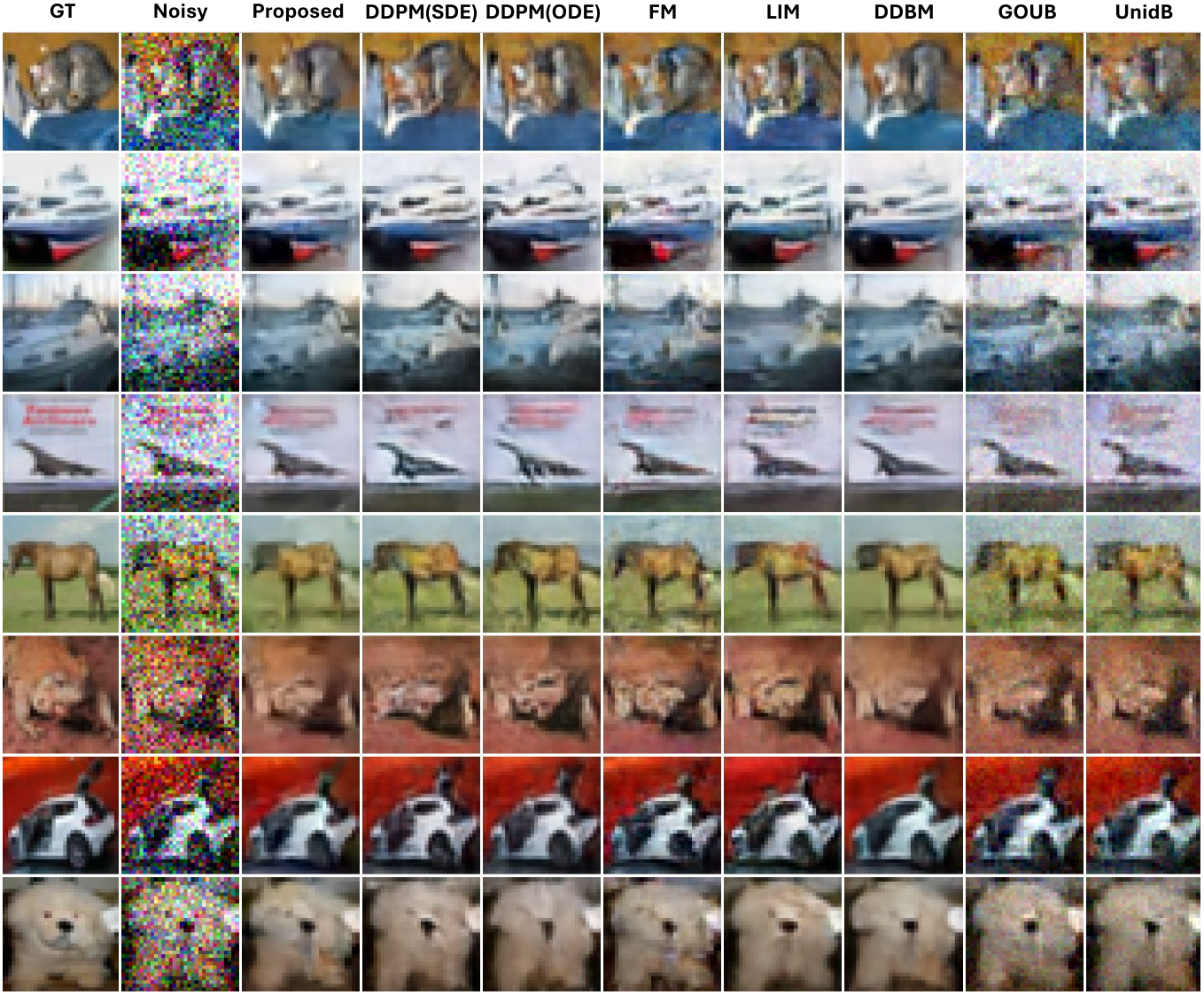}
\caption{Qualitative comparisons of image denoising based on CIFAR-10 with the noise scaling parameter $\sigma=0.36$.}
\label{fig:CIFAR_experiment_3}
\end{figure}

From Figures \ref{fig:CIFAR_experiment_1}--\ref{fig:CIFAR_experiment_3}, it can be seen that the denoising quality of our method is better, especially for larger noise scales. When $\sigma=1$, the noisy image is almost pure noise and the original content is invisible. However, our method can still recover the main structure in the figures and distortions and blur are more considerable in figures recovered by other baselines. As $\sigma$ continues to decrease, the performance gain remains and the figure corresponding to our method has relatively clearer edges and details.

\FloatBarrier

\subsubsection{CelebA-64 and AFHQ-64 inpainting}
\label{app:inpainting-qualitative}

\begin{figure}[htbp]
\centering
\includegraphics[width=6.5in]{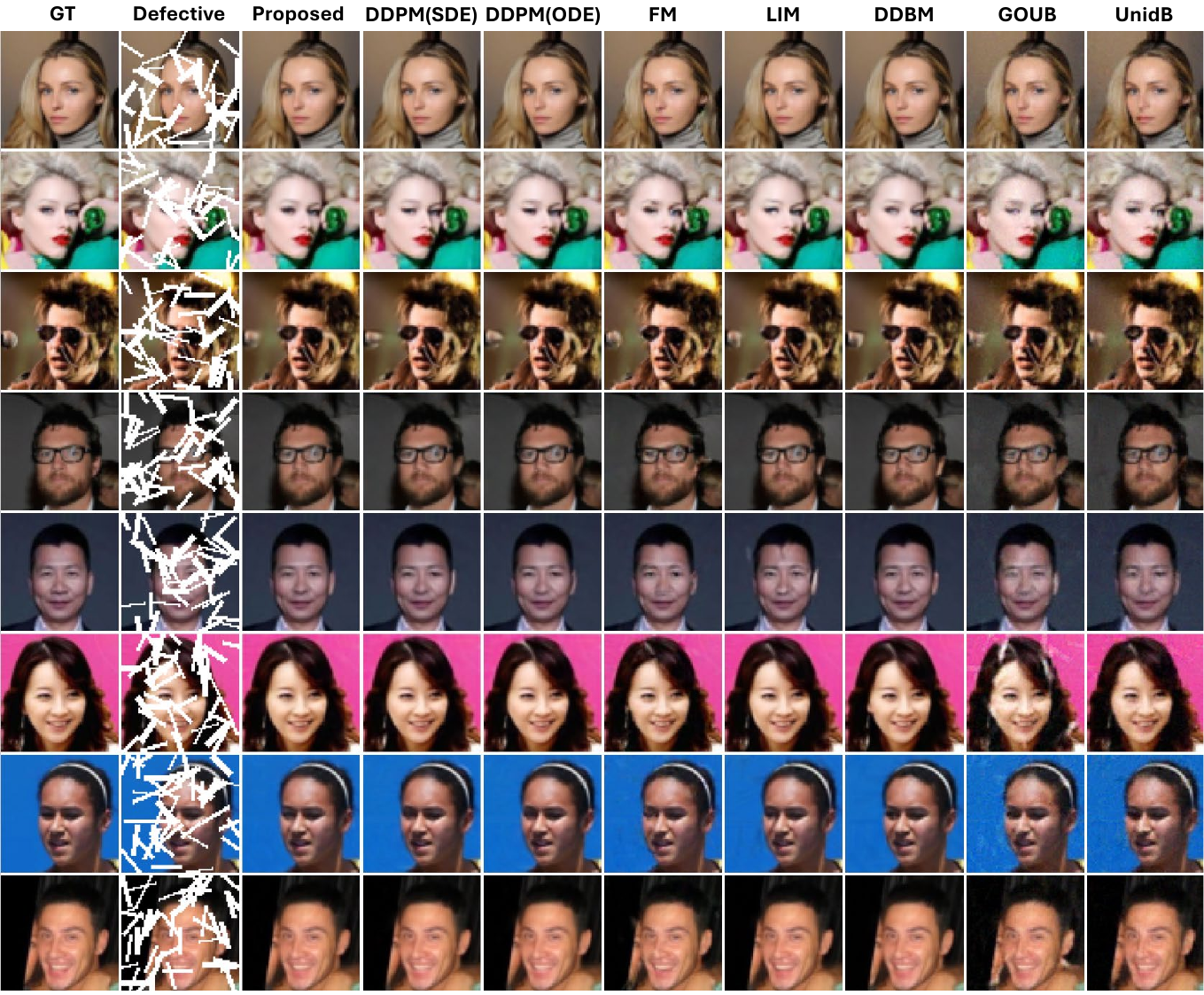}
\caption{Qualitative comparisons of inpainting based on the CelebA-64 dataset.}
\label{fig:CelebA_experiment}
\end{figure}

\begin{figure}[htbp]
\centering
\includegraphics[width=6.5in]{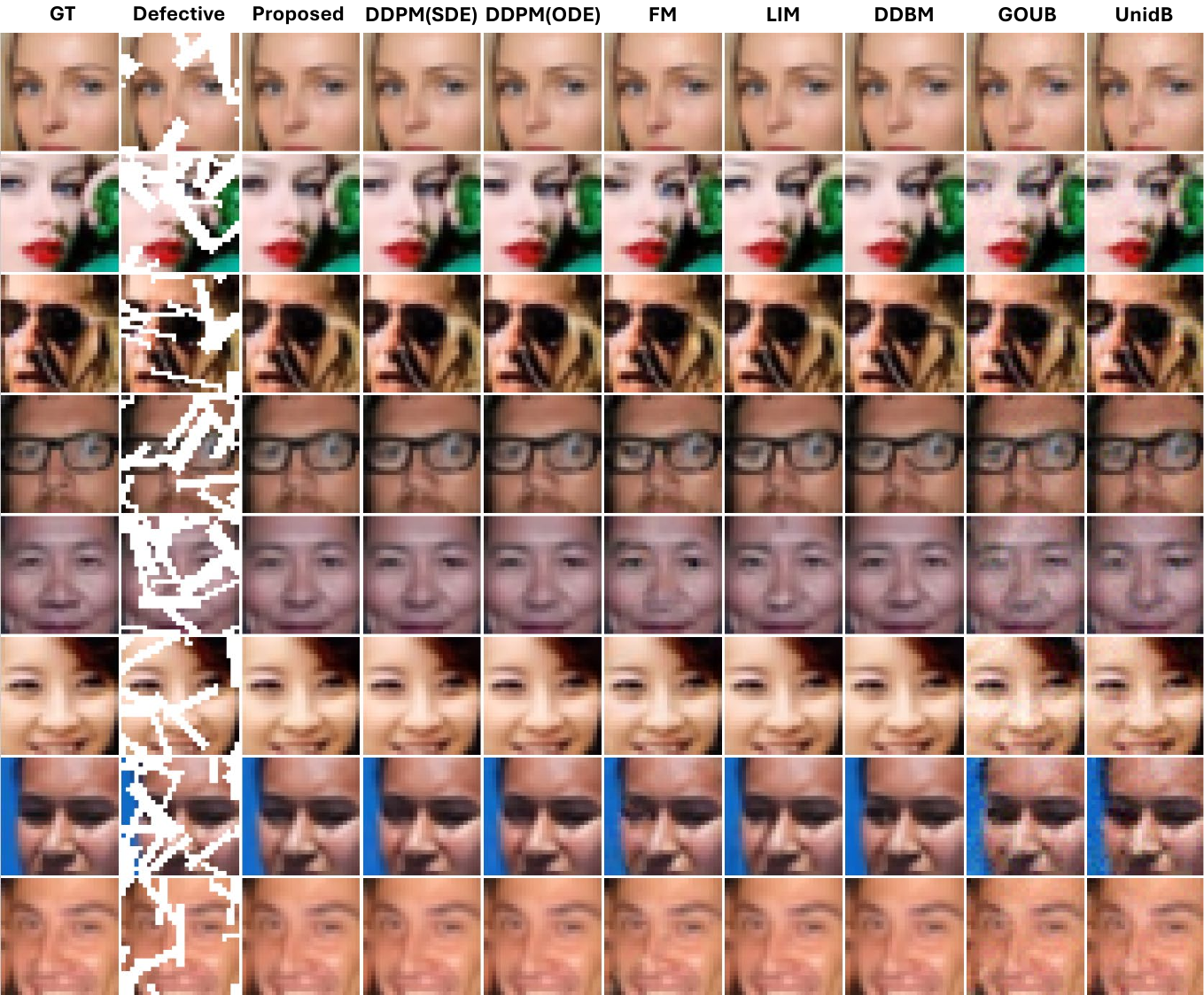}
\caption{Detailed comparison of the zoomed-in version of recovered images based on the CelebA-64 dataset.}
\label{fig:CelebA_experiment_detail}
\end{figure}

\begin{figure}[htbp]
\centering
\includegraphics[width=6.5in]{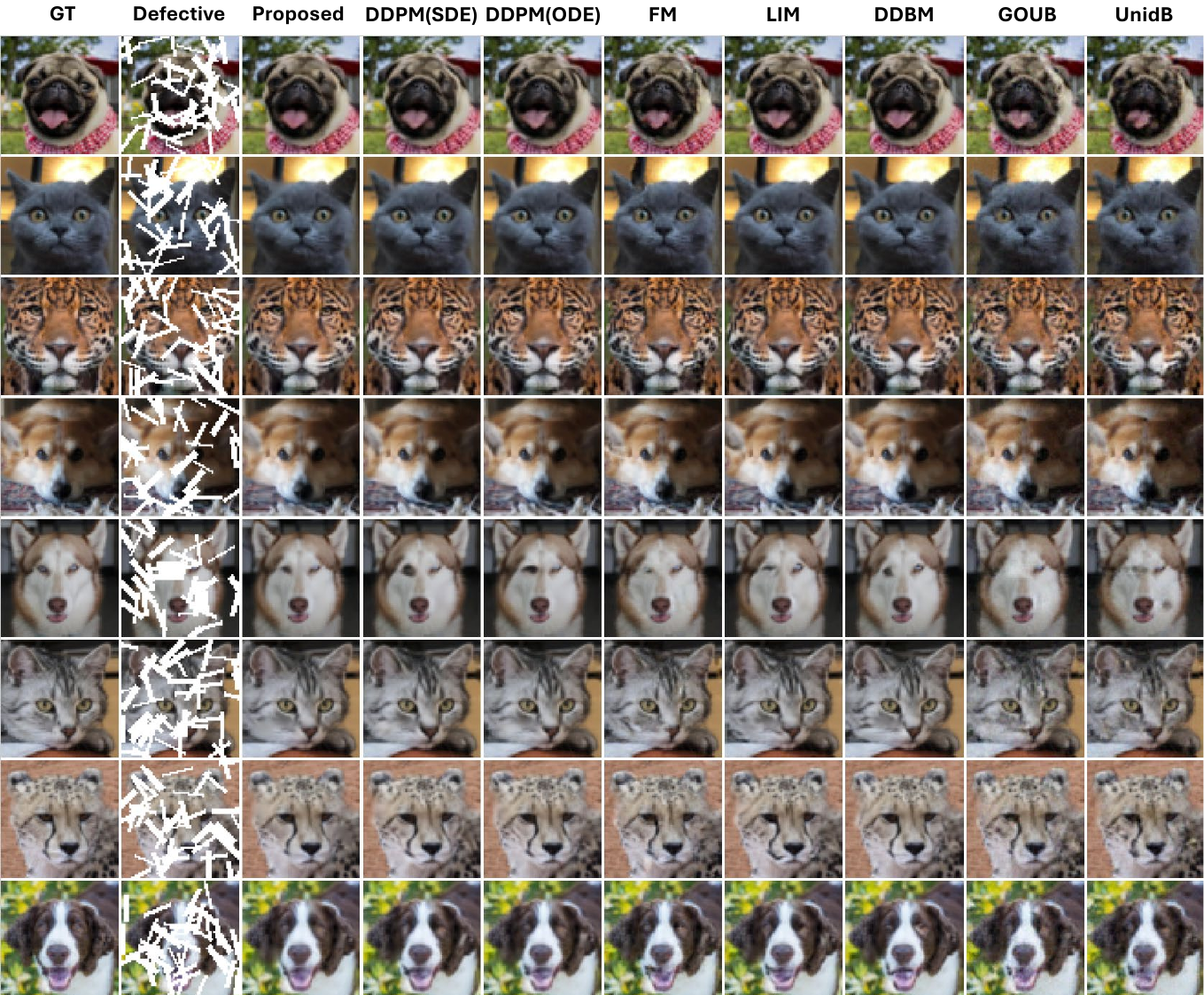}
\caption{Qualitative comparisons of inpainting based on the AFHQ-64 dataset.}
\label{fig:AFHQ_experiment}
\end{figure}

\begin{figure}[htbp]
\centering
\includegraphics[width=6.5in]{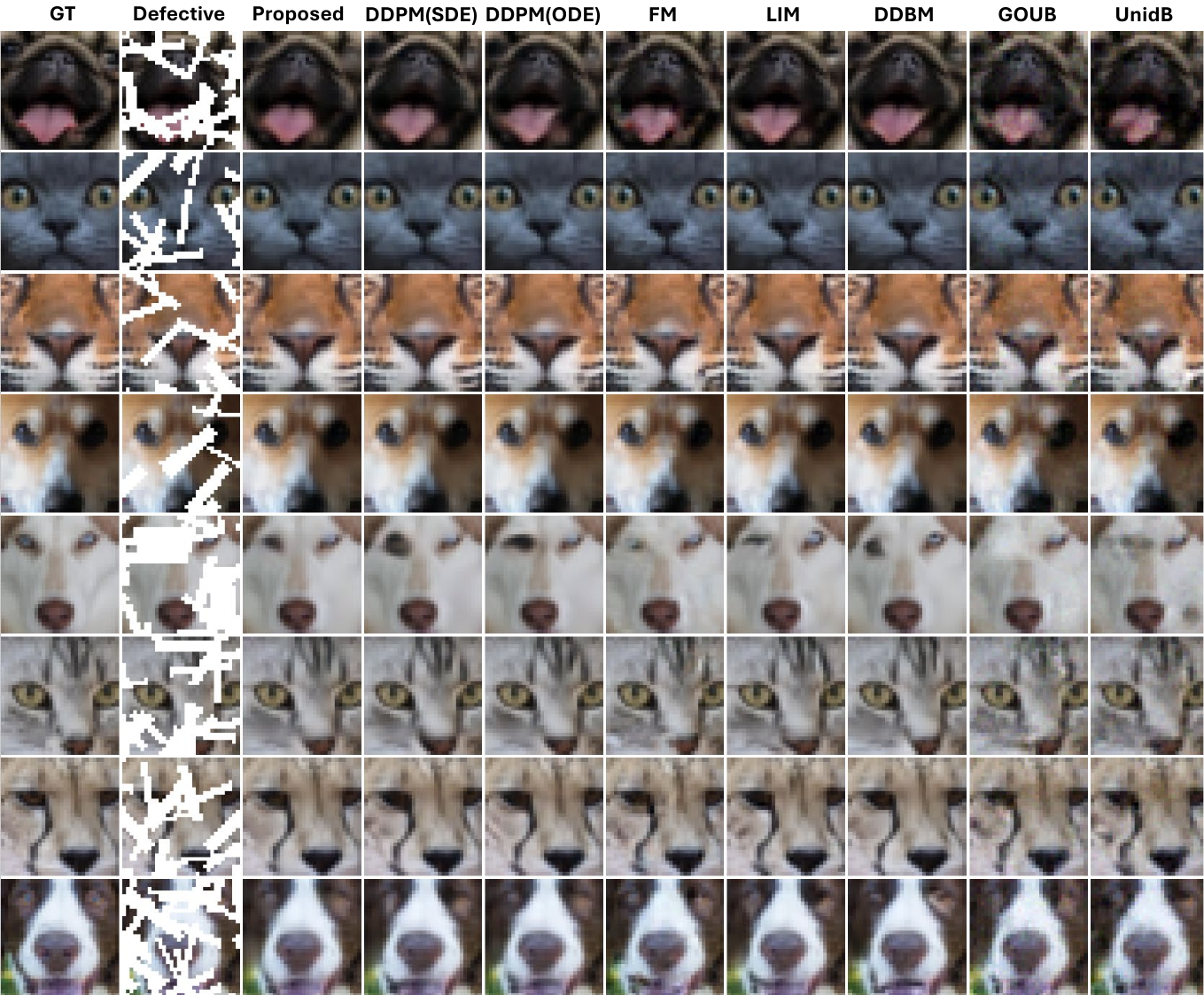}
\caption{Detailed comparison of the zoomed-in version of recovered images based on the AFHQ-64 dataset.}
\label{fig:AFHQ_experiment_detail}
\end{figure}

The comparison is interpreted through both accuracy and structure. A favorable full-image score should be accompanied by accurate hole colors, consistent placement of facial parts and preservation of thin structures. Conversely, reduced missing-region PSNR with improving visible-region PSNR indicates that the ODE is not refining all regions equally. Similar results can be seen from Figures \ref{fig:CelebA_experiment} and \ref{fig:AFHQ_experiment}. The zoomed-in versions are also provided for further comparisons in Figures \ref{fig:CelebA_experiment_detail} and \ref{fig:AFHQ_experiment_detail}. It can be seen that there are visible blurs, distortions or artifacts in recovered images of baselines. For example, in Figure \ref{fig:CelebA_experiment_detail}, eye locations exhibit considerable blurring for FM, GOUB and UniDB, especially when the eyes are almost completely obscured (e.g., the fifth row in Figure \ref{fig:AFHQ_experiment_detail}). Moreover, the nose and mouth can be smudged together and face contours are distorted. We emphasize that even if images of some baselines appear to have been restored well, there are still some subtle differences that are invisible to the human eye. In this case, quantitative result comparisons based on various metrics in Tables \ref{tab:experiment 3} and \ref{tab:experiment 4} are important.

\end{document}